\documentclass[11pt]{article}

\usepackage[utf8]{inputenc}
\usepackage[T1]{fontenc}
\usepackage{lmodern}
\usepackage[margin=1in]{geometry}
\usepackage{microtype}
\usepackage{pdflscape}

\usepackage{graphicx}
\usepackage{caption}
\usepackage{subcaption}
\usepackage{booktabs}
\usepackage{array}
\usepackage{tabularx}
\usepackage{multirow}
\usepackage{makecell}

\usepackage{amsmath}
\usepackage{amssymb}
\usepackage{siunitx}
\DeclareSIUnit{\points}{points}
\DeclareSIUnit{\measurements}{measurements}
\DeclareSIUnit{\impulse}{impulse}
\DeclareSIUnit{\byte}{B}
\DeclareSIUnit{\foot}{ft}

\usepackage{xurl}
\usepackage[hidelinks]{hyperref}
\newcommand{\pathurl}[1]{\nolinkurl{#1}}

\newcommand\blfootnote[1]{ 
  \begingroup 
    \renewcommand\thefootnote{}  
    \footnotetext{#1}%
  \endgroup
}

\usepackage{authblk}

\usepackage[
  backend=biber,
  style=numeric-comp,
  sorting=none,
  natbib=true,
  giveninits=true,
  maxbibnames=99,
  doi=true,
  isbn=false,
  url=true
]{biblatex}
\title{INSIGHTS: a High-Density, Multi-Metropolitan-Scale Aerial LiDAR Dataset for Transportation Digital Twins \blfootnote{DISTRIBUTION STATEMENT A. Approved for public release. Distribution is unlimited.
This material is based upon work supported by the Department of Transportation under Air Force Contract No. FA8702-15-D-0001 or FA8702-25-D-B002. Any opinions, findings, conclusions or recommendations expressed in this material are those of the author(s) and do not necessarily reflect the views of the Department of Transportation. 

© 2026 Massachusetts Institute of Technology.

Delivered to the U.S. Government with Unlimited Rights, as defined in DFARS Part 252.227-7013 or 7014 (Feb 2014). Notwithstanding any copyright notice, U.S. Government rights in this work are defined by DFARS 252.227-7013 or DFARS 252.227-7014 as detailed above. Use of this work other than as specifically authorized by the U.S. Government may violate any copyrights that exist in this work.}}

\author[1]{Jeffrey Liu\thanks{Corresponding author: \texttt{Jeffrey.Liu@ll.mit.edu}}}
\author[1]{James Kuczynski}
\author[1]{Richard Gervin}
\author[1]{Emma McDaniel}
\author[1]{John Aldridge}

\affil[1]{MIT Lincoln Laboratory, Lexington, Massachusetts, USA}

\date{}

\begin{document}

\maketitle

\begin{abstract}
High-density airborne LiDAR can support transportation digital twins by providing detailed three-dimensional measurements of road networks, pedestrian infrastructure, bridges, rail corridors, roadside assets, terrain, vegetation, and the surrounding built environment. We present INSIGHTS, the \textbf{In}frastructure \textbf{S}ystems \textbf{I}nsights through \textbf{G}eospatial-sensing for \textbf{H}olistic \textbf{T}ransportation \textbf{S}olutions dataset, a high-density airborne LiDAR resource developed by MIT Lincoln Laboratory and sponsored by the U.S. Department of Transportation Advanced Research Projects Agency - Infrastructure (ARPA-I). INSIGHTS covers approximately $1.6 \times 10^3~\si{\square\kilo\meter}$ across the Salt Lake City and Denver metropolitan regions and surrounding transportation corridors, with more than 140 billion points across 82{,}429 tiles. The release includes three complementary products: processed LiDAR point clouds with SpatioTemporal Asset Catalog (STAC) and GeoParquet indexes, GIS-derived surface labels for mapped transportation surfaces, and a \SI{1.08}{\square\kilo\meter} manually annotated semantic segmentation subset with transportation-oriented surface and roadside infrastructure classes. These products support geospatial analysis, weakly supervised learning, semantic segmentation, and transportation digital twin workflows. The LiDAR corpus is research-grade: local geometry is millimetric, but documented georegistration, inter-sortie consistency and noise limitations require user-side assessment.
\end{abstract}

\begin{figure}[htbp]
  \centering
  \includegraphics[width=\linewidth]{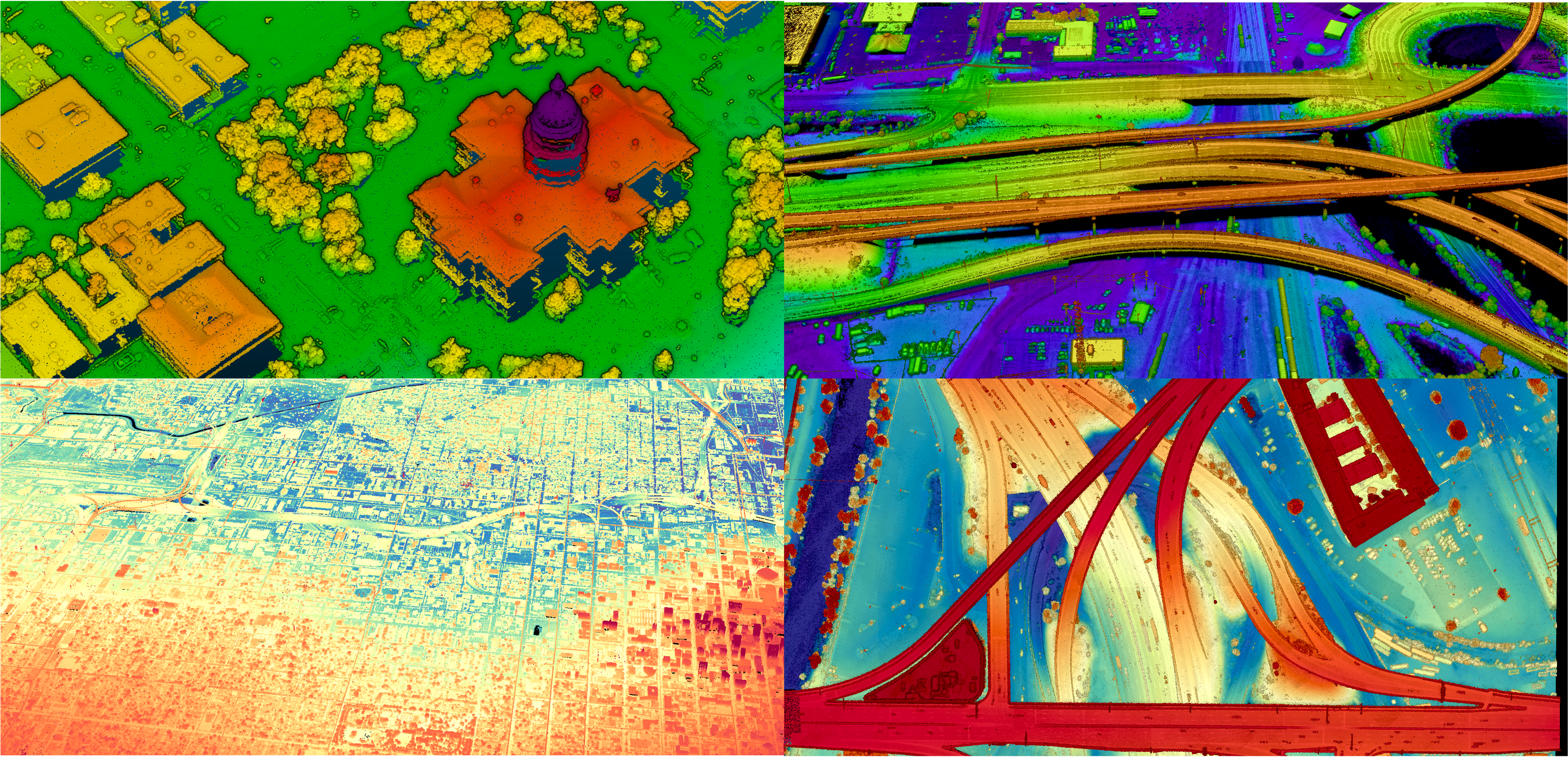}
  \caption{Sample renderings of INSIGHTS point clouds. Colorado State Capitol (top left), SLC ``Spaghetti Junction'' (top right), aerial view of Salt Lake City (bottom left), and Denver ``Mousetrap'' interchange (bottom right).}
  \label{fig:overview-renderings}
\end{figure}

\section*{Background \& Summary}

Transportation agencies increasingly rely on digital representations of infrastructure systems to support asset management, operational monitoring, planning, resilience analysis, simulation, and post-event response. For transportation applications, digital twins are often framed as integrated decision-support environments that combine geospatial data, infrastructure inventories, operational sensing, and predictive models. Their practical value depends in part on spatial data that are metrically accurate, geographically continuous, and detailed enough to resolve transportation-relevant infrastructure. For many applications, the relevant features are not only terrain and buildings, but also road surfaces, sidewalks, driveways, rail corridors, bridges, guardrails, barriers, traffic signals, light poles, utility boxes, power lines, and other transportation network assets. These features are often small, spatially distributed, and operationally important, making dense three-dimensional measurements useful for both automated analysis and human interpretation.

Existing public airborne LiDAR resources only partially satisfy these requirements. Public semantic segmentation benchmarks such as ISPRS Vaihingen \cite{ISPRS_Vaihingen_Niemeyer2014}, LASDU \cite{LASDU_Ye2020}, DublinCity \cite{DublinCity_Zolanvari2019}, DALES \cite{DALES_Varney2020}, ECLAIR \cite{ECLAIR_Melekhov2024}, and FRACTAL \cite{FRACTAL_Gaydon2024} have provided important testbeds for three-dimensional scene understanding, but they generally operate at site or city scale, or use semantic taxonomies designed for generic urban mapping rather than transportation infrastructure analysis. Conversely, regional and national elevation programs such as USGS 3DEP, the Actueel Hoogtebestand Nederland, and France LiDAR HD provide broad-area open LiDAR coverage and standardized elevation products, but are primarily designed for topographic mapping and operational elevation data delivery rather than fine-grained transportation semantic segmentation~\cite{USGS_3DEP_Lukas2016,USGS_3DEP_Standards,AHN_Dataroom,AHN_PDOK,IGN_LiDARHD_Program,IGN_LiDARHD_FAQ}. These resources are complementary to, but not direct substitutes for, a high-density transportation-oriented LiDAR data resource with both broad spatial coverage and explicit label provenance.

We introduce INSIGHTS, the \textbf{In}frastructure \textbf{S}ystems \textbf{I}nsights through \textbf{G}eospatial-sensing for \textbf{H}olistic \textbf{T}ransportation \textbf{S}olutions dataset, a high-density airborne LiDAR dataset developed by MIT Lincoln Laboratory and sponsored by the U.S. Department of Transportation Advanced Research Projects Agency - Infrastructure (ARPA-I) \cite{usdot_arpa_i}. INSIGHTS covers the Salt Lake City, Utah and Denver, Colorado metropolitan regions, including urban cores and surrounding transportation corridors; Figure~\ref{fig:overview-renderings} shows representative renderings of the released point clouds. The dataset is divided into 82{,}429 spatial tiles spanning \SI{1610.5}{\square\kilo\meter} summed over tile footprints, or \SI{1463.2}{\square\kilo\meter} of unique ground once the overlapping footprints are merged into a single extent, and contains more than 140 billion points, giving an average nominal point density of approximately \SI{87.0}{\points\per\square\meter} within a tile. The collection includes dense urban areas, suburban and rural corridors, mountainous terrain, vegetation, agricultural land, open water, and other land-cover types, providing a heterogeneous set of scenes relevant to transportation infrastructure analysis.

The INSIGHTS release is organized into three complementary data products. The first product, \texttt{INSIGHTS-LiDAR}, provides the processed airborne LiDAR point cloud corpus. This product is the primary geometric data record and includes tile-level metadata, a static STAC catalog, and a GeoParquet index to support spatial filtering, attribute-based discovery, and selective retrieval. This organization is intended to make the full corpus usable for visualization, geospatial analysis, derived-product generation, large-scale point cloud learning, and integration with external transportation and geographic information systems.

The second product, \texttt{INSIGHTS-GIS-Surface-Labels}, provides broader surface labels derived from external GIS layers where suitable transportation surface polygons are available. In the current release, this product is generated over the portion of the dataset overlapping Denver Regional Council of Governments planimetric data coverage, meaning surveyed two-dimensional feature outlines mapped in plan view, using GIS layers for sidewalks, driveways, and edge-of-pavement road surfaces. These labels provide larger-area surface-class information than the manually annotated subset, but they have different provenance and should be interpreted accordingly. Their accuracy depends on the completeness, spatial accuracy, temporal currency, and semantic definitions of the source GIS layers, as well as the registration agreement between the GIS polygons and the LiDAR point cloud. This product is therefore best suited for weak supervision, large-area surface analysis, surface-class pretraining, and comparison with agency GIS records rather than as independently hand-verified point-level ground truth.

The third product, \texttt{INSIGHTS-Manual-Semantic-Labels}, provides a QC-stratified human-annotated point-level semantic segmentation subset. The annotation taxonomy was developed through engagement with transportation stakeholders and is organized around transportation-relevant surface and infrastructure classes. It distinguishes vehicular, pedestrian, rail, and bridge surfaces, as well as roadside infrastructure categories including guardrails, barriers, power lines, traffic signals, light poles, utility boxes, and other miscellaneous infrastructure. Because manual annotation of dense airborne LiDAR under operational schedule constraints produced heterogeneous label quality, this product is released with explicit tile-level QC metadata rather than as a conventional train/validation/test benchmark. The release includes a curated evaluation subset of 31 Tier~1 tiles, auxiliary labels for 24 Tier~2 tiles, and metadata for 8 Tier~0 tiles that were confirmed to contain no features of interest. Labels for Tier~3 and Tier~4 tiles are not released because these tiles were found to require major reworking or to be essentially unannotated.

\texttt{INSIGHTS-LiDAR} is a research-grade product rather than a survey-grade one. Its local geometry is millimetric, but its absolute georegistration, its consistency between sorties, and its residual noise all require user-side assessment before operational use. \emph{Technical Validation} characterizes each of these, and \emph{Usage Notes} states what they mean in practice. We document the known defects in full so that users can mitigate them, rather than discover them.

The INSIGHTS-LiDAR data records exist in the context of many existing aerial LiDAR datasets; Table~\ref{tab:airborne_lidar_comparison} compares the released dataset with representative public airborne LiDAR datasets and operational elevation programs. The table summarizes properties that affect reuse: spatial extent, point density, labeled area, annotation provenance, and the degree to which the semantic classes distinguish transportation-relevant infrastructure. This context is useful for interpreting the role of INSIGHTS within the broader ecosystem of public LiDAR resources. Existing airborne LiDAR benchmarks provide important annotated testbeds for 3D scene understanding, while national and regional elevation programs provide broad-area topographic coverage. INSIGHTS is positioned between these categories: it combines metropolitan-scale high-density airborne LiDAR coverage with a manually annotated transportation-oriented subset and tile-level geospatial access records.

Comparisons of scale across airborne LiDAR datasets are complicated by the term ``large-scale'' being applied at site, city, metropolitan and regional extents alike, which differ by orders of magnitude in area. Table~\ref{tab:airborne_lidar_comparison} therefore reports extent, point count and density explicitly.

\begin{landscape}
\begin{table}[p]
\centering
\caption{Contextual comparison of INSIGHTS with representative public airborne LiDAR resources. The table summarizes characteristics relevant to dataset reuse, including primary purpose, spatial extent, point density, labeled or classified data products, label provenance, and transportation-relevant semantic granularity. Values are approximate where source publications or documentation report rounded quantities, benchmark subsets, or collection-level summaries.}
\label{tab:airborne_lidar_comparison}
\scriptsize
\renewcommand{\arraystretch}{1.15}
\begin{tabularx}{\linewidth}{@{}p{0.1\linewidth} p{0.12\linewidth} p{0.11\linewidth} p{0.10\linewidth} p{0.11\linewidth} X X@{}}
\toprule
\textbf{Dataset} &
\textbf{Purpose} &
\textbf{Extent / Scale} &
\textbf{Density} &
\textbf{Labeled Area} &
\textbf{Class Provenance} &
\textbf{Transportation Semantics} \\
\midrule

\multicolumn{7}{@{}l}{\textbf{\textit{Annotated airborne LiDAR benchmarks}}} \\
\midrule

ISPRS Vaihingen 3D~\cite{ISPRS_Vaihingen_Niemeyer2014}
& semantic segmentation benchmark
& \SI{0.3}{\square\kilo\meter}; site
& \SI{6}{\points\per\square\meter}
& \SI{0.3}{\square\kilo\meter} [0.3 manual]
& human-annotated benchmark
& No transportation-specific ground or infrastructure classes \\

\midrule
LASDU~\cite{LASDU_Ye2020}
& semantic segmentation benchmark
& \SI{1}{\square\kilo\meter}; site
& \SI{3.5}{\points\per\square\meter}
& \SI{1}{\square\kilo\meter} [1 manual]
& human-annotated benchmark
& No transportation-specific ground or infrastructure classes \\

\midrule
DublinCity~\cite{DublinCity_Zolanvari2019}
& urban scene segmentation benchmark
& \SI{2}{\square\kilo\meter}; city
& \SI{300}{\points\per\square\meter}
& \SI{2}{\square\kilo\meter} [2 manual]
& human-annotated benchmark
& Includes street and sidewalk classes \\

\midrule
DALES~\cite{DALES_Varney2020}
& large-area urban/rural segmentation benchmark
& \SI{10}{\square\kilo\meter}; city
& \SI{50}{\points\per\square\meter}
& \SI{10}{\square\kilo\meter} [partial manual]
& hybrid annotation: automated ground/building with manual refinement
& No transportation-specific ground or infrastructure classes \\

\midrule
ECLAIR~\cite{ECLAIR_Melekhov2024}
& airborne LiDAR segmentation benchmark
& \SI{10}{\square\kilo\meter}; city
& \SI{50}{\points\per\square\meter}
& \SI{10}{\square\kilo\meter} [--]
& machine-annotated and expert-curated
& No transportation-specific ground or infrastructure classes \\

\midrule
FRACTAL~\cite{FRACTAL_Gaydon2024}
& large-area segmentation benchmark
& \SI{250}{\square\kilo\meter}; city
& \SI{37}{\points\per\square\meter}
& \SI{250}{\square\kilo\meter} [--]
& machine-annotated with manual correction or audit
& No transportation-specific ground or infrastructure classes \\

\midrule
\multicolumn{7}{@{}l}{\textbf{\textit{Large-area operational elevation programs}}} \\
\midrule

USGS 3DEP~\cite{USGS_3DEP_Lukas2016,USGS_3DEP_Standards}
& national elevation program
& United States; national
& QL2 $\geq$\SI{2}{\points\per\square\meter}, QL0--QL1 $\geq$\SI{8}{\points\per\square\meter}
& not a semantic benchmark
& standardized elevation and classified LiDAR products produced
& Generic topographic classes; not designed for transportation-specific semantic segmentation \\

\midrule
Actueel Hoogtebestand Nederland (AHN)~\cite{AHN_Dataroom,AHN_PDOK,AHN_Quality}
& national elevation program
& Netherlands; national
& at least 10 height \si{\measurements\per\square\meter}
& not a semantic benchmark
& classified point clouds and derived raster products, including DTM and DSM products
& Generic elevation and object-removal products; not designed for transportation-specific semantic segmentation \\

\midrule
France LiDAR HD~\cite{IGN_LiDARHD_Program,IGN_LiDARHD_FAQ}
& national high-density LiDAR program
& France and DROM, except French Guiana; national
& $\geq10$ \si{\impulse\per\square\meter} ($\geq5$ \si{\impulse\per\square\meter} at 3200+ m elev.)
& not a semantic benchmark
& classified point clouds with 11 categories, including ground, vegetation, buildings, water, bridge deck, and related classes
& Generic topographic and land-cover classes; includes bridge-deck class \\

\midrule
\multicolumn{7}{@{}l}{\textbf{\textit{This dataset}}} \\
\midrule

INSIGHTS
& transportation-oriented airborne LiDAR data resource with QC-stratified manual semantic labels
& \SI{1610}{\square\kilo\meter}; metropolitan
& \SI{87}{\points\per\square\meter}
& \SI{1.08}{\square\kilo\meter} [QC-stratified manual]
& human-annotated subset within a larger high-density airborne LiDAR corpus; Tier~1 curated evaluation labels and Tier~2 auxiliary labels released
& Separate classes for road, sidewalk, driveway, trail, rail, bridge, misc. surfaces, and roadside infrastructure including guardrails, barriers, power lines, traffic signals, light poles, utility boxes, and misc. infra. \\

\bottomrule
\end{tabularx}
\end{table}
\end{landscape}

\section*{Methods}

\subsection*{Stakeholder engagement}
\label{subsub:stakeholders}
The construction of the INSIGHTS dataset was done in collaboration with a number of stakeholder organizations: the United States Department of Transportation (USDOT), Utah Department of Transportation (UDOT), Colorado Department of Transportation (CDOT), Salt Lake City (SLC), and the Denver Regional Council of Governments (DRCOG). Stakeholder input determined the data collection areas of interest and the annotation label classes. Volunteers from CDOT and DRCOG also contributed annotations.

To determine the data collection flight targets, a number of meetings were held both individually and jointly among multiple stakeholders. The flight targets balanced stakeholder priorities with anticipated available flight time.

The researchers also solicited information from the stakeholders to determine the classes of interest for segmentation annotation through a series of interviews and stakeholder-provided documentation. The identified assets include roadway elements such as shoulders, lanes, and pavement conditions, safety features including guardrails and barriers, roadside infrastructure such as lights and power lines, structural components like bridges and culverts, environmental considerations such as stormwater infrastructure and wildlife fencing, and geohazard monitoring for slope stability and debris flow risks. UDOT and CDOT each provided a full asset category list through this process. From the provided asset categories, the researchers selected the top categories in terms of priority and feasibility, and compiled them into the hierarchical taxonomy provided in Figure~\ref{fig:level_diagram}.

Following the flight campaign, the processed point cloud data were distributed to the stakeholder organizations, and an instructional workshop was held to inform the stakeholder organizations on how to leverage the data.

\subsection*{Data collection campaign}
\label{sub:flight_campaign}
The flight campaign was conducted between June 8--17, 2025. The sensor was flown on a Twin Otter (DHC-6-300) airframe at 13.3 kft above ground level. Collections were conducted at night to minimize the effects of solar interference, and two two-hour sorties were conducted per night. Flight lines were chosen to address airspace deconfliction and fuel limitations.

The data were collected in two distinct modes: line-following mode for highway collections (I25, I70, I80, I15), and raster wide-area scan for the downtown SLC, Denver, and Front Range collections. Line-following mode incorporates two overlapping passes, intended to provide complete coverage of highways while maintaining side-wall data collection. The ground strip illuminated by a single pass is referred to below as a swath. Raster mode collections were flown on a grid pattern with both N/S and E/W passes to obtain multiple perspectives on each target. Coverage achieved in practice is assessed in Technical Validation, which documents one band in \texttt{DRCOG} where adjacent swaths did not overlap. 110 ground control points (GCPs) were placed throughout the collection area to aid with georegistration. 

\subsection*{Sensor-to-L3 point cloud processing}
\label{sub:sensor-to-l3-processing}

The data for INSIGHTS were collected with the PHOENIX High CASTLE (PHOton Exploration and Novel Imaging eXperiments High-altitude Collaborative Airborne System for Tactical Lidar Experimentation, abbreviated to PHC) airborne LiDAR system, a Geiger-mode avalanche photodiode (Gm-APD) instrument developed at MIT Lincoln Laboratory~\cite{mitll_phoenix_high_castle}. The system is designed for diffraction-limited operation, meaning the finest optical resolution attainable given the spreading of light, which is achieved through a divergent transmit laser beam and 5x zoom receiver optics. 

The raw measurements collected by the PHOENIX High CASTLE system were processed into georegistered Level 3 (L3) point cloud products using the Gm-APD LiDAR processing approach described by Rivera et al.~\cite{real_time_processing}. Gm-APD airborne LiDAR differs from conventional linear-mode airborne laser scanning in that the sensor records sparse single-photon-sensitive detections at high data rates. These measurements provide dense three-dimensional sampling over large areas, but the raw detections include substantial temporal and spatial clutter and must be integrated across time, viewing geometry, and platform motion before they can be used as stable geospatial point cloud products.

The sensor-to-L3 processing chain proceeds from multiple asynchronous time-tagged data streams through coincidence-based filtering that retains physically consistent returns, then registers and aggregates the resulting short-integration products into multi-view point clouds, and finally applies aggregate coincidence processing to the aligned detections. Two consequences bear on interpreting the release. The aggregation is multi-view, so the relative geometry of a surface within a tile is tied together before the product is written, which is what the local precision measured in \emph{Technical Validation} reflects. And because the raw detections carry substantial temporal and spatial clutter, residual clutter surviving aggregation is expected rather than anomalous, which is what the noise characterization quantifies.

\subsection*{Ground control point registration}
\label{sub:gcp-registration}

The GCPs were used to improve the absolute georegistration of the processed L3 point clouds. The 110 GCP locations were randomly divided into two disjoint sets: approximately three quarters of the GPS-surveyed locations were used to estimate the post-processing registration adjustment, while the remaining one quarter were held out for independent validation of the final post-shift point cloud accuracy. This separation was used to reduce the risk of reporting registration accuracy only at the points used to estimate the transformation. The surveyed control point coordinates are not part of the released dataset, which bounds what the residuals reported in Technical Validation can establish; see \emph{LiDAR georegistration validation}.

For each GCP used in registration, a corresponding location was identified in the LiDAR point cloud. These GPS-to-LiDAR correspondences were used to estimate an optimal rigid transformation between the surveyed control locations and their corresponding LiDAR-derived positions. The transformation was estimated using random sample consensus (RANSAC), which provided robustness to mismatched or locally ambiguous correspondences. The resulting transformation was then applied to the processed point cloud data before tiling and distribution. This procedure produced a single georegistered point cloud product while retaining an independent checkpoint set for evaluating residual absolute error after registration. 

\subsection*{Tiling, coordinate systems, and point cloud packaging}

The processed L3 point clouds were organized into sortie-specific tile sets for distribution. A \emph{sortie} is the data collected in a single flight, or in a group of related flights over the same target area, and is the unit by which the release is organized. Tiling was performed independently for each sortie, rather than by imposing a single global grid across the full release. As a result, tile coordinates should be interpreted within the context of the sortie that produced them. Individual tile identifiers use the form \pathurl{X{tile_x}_Y{tile_y}}, where \pathurl{tile_x} and \pathurl{tile_y} are integer coordinates in the sortie-level tiling system. Because tile identifiers are only unique within a sortie, the release uses the compound identifier \pathurl{{sortie}_X{tile_x}_Y{tile_y}} as the unique item identifier for STAC and GeoParquet records.

The sortie-level tiling grids are not generally aligned to geographic latitude--longitude axes or to a single project-wide Cartesian grid. Tile geometries were therefore inherited from the tiling output rather than reconstructed from axis-aligned bounding boxes. The tiling output provides a geometry-to-point-cloud-file mapping, which was used as the basis for both the GeoParquet index and the STAC item records. These geometries represent the nominal tile footprints used for indexing and discovery. They are not necessarily equivalent to the convex hull or occupied footprint of the point returns within each tile, particularly near the boundary of a sortie where the LiDAR returns may fill only part of the nominal tile footprint.

Because sorties overlap spatially, the same ground can fall in tiles from more than one sortie. We tile each sortie independently and retain the results separately rather than merging overlapping acquisitions into a composite, which preserves sortie-level provenance; the consequences for coverage and density are set out in Data Records. Depending on the analysis, these overlapping tiles may be treated as independent observations, filtered by sortie or acquisition time, or combined in a downstream processing step.

Point clouds were stored in local projected coordinate reference systems appropriate to the collection region. The Colorado data use EPSG:6430, \texttt{NAD83(2011) / Colorado North (ftUS)}. The Utah data use EPSG:6626, \texttt{NAD83(2011) / Utah North (ftUS)}. Both are NAD83(2011)-based projected coordinate reference systems with easting and northing axes in US survey feet and are intended for engineering survey and topographic mapping applications. The files declare a \emph{compound} coordinate reference system whose vertical component is \texttt{NAVD88 height (ftUS)}, EPSG:6360 using GEOID18, so elevations are orthometric gravity-related heights and all three coordinates are in US survey feet rather than metres. Coordinate reference system information was preserved in the point cloud files and was also propagated into the metadata records. During index construction, the EPSG code for each tile was read from the point cloud file using \texttt{laspy} and recorded in the corresponding STAC and GeoParquet fields.

Released point cloud assets follow a directory structure that preserves sortie-level organization and distinguishes source LAS files from cloud-optimized LAZ files. A representative path is:
\begin{center}
\pathurl{s3://arpa-i-insights/lidar/v1/data/SLC/Dissemination/L3_laz/253504S0621810W_PHC_SLC_20250616_045353182826_000_007_01_PC3_X047_Y009.copc.laz}
\end{center}
The path structure can be interpreted as:
\begin{center}
\pathurl{s3://{bucket}/{product}/{version}/{data_or_stac}/{sortie}/Dissemination/L3_{filetype}/{filename}}
\end{center}
The filename encodes a sortie reference coordinate, the PHC sensor identifier, the sortie name, an acquisition timestamp, additional processing or product identifiers, and the sortie-level tile coordinates. In the example above, \texttt{253504S0621810W} is the sortie reference coordinate, \texttt{SLC} is the sortie name, \pathurl{20250616_045353182826} encodes the sortie start timestamp, \pathurl{000_007_01} represents processing parameters, \pathurl{PC3} indicates that it's a level 3 point cloud product, and \pathurl{X047_Y009} is the tile identifier.

For each tile, metadata were computed directly from the released point cloud file and the tiling output. The point count was read from the point cloud header. The bounding box was inferred from the header minimum and maximum coordinate values. Elevation summary statistics, including minimum, maximum, mean, and median elevation, were computed by reading the point coordinates with \texttt{laspy} and applying \texttt{numpy} summary operations to the vertical coordinate values. The datetime was parsed from the filename. Asset links were generated by preserving the relative directory structure used in the processing environment and replacing the local root with the corresponding public \pathurl{s3://} and HTTPS prefixes.

The release includes both LAS and cloud-optimized point cloud (COPC) LAZ~\cite{bell2021copc} representations of the L3 point cloud tiles. The LAS files are retained as backwards-compatible provenance-preserving source point cloud products. The COPC LAZ files provide a compressed, cloud-optimized representation intended for general use, selective access, visualization, and scalable geospatial workflows.

\subsection*{GIS-derived surface labels}
\label{sub:gis-surface-labels}

In addition to the manually annotated semantic segmentation subset, we generated a GIS-derived surface-label product for a portion of the INSIGHTS dataset overlapping the Denver Regional Council of Governments (DRCOG) planimetric data coverage. This product, denoted INSIGHTS-GIS-Surface-Labels, was constructed from the 2024 DRCOG polygon layers for sidewalks, driveways, and edge-of-pavement surfaces~\cite{drcog_sidewalk_polygons_2024,drcog_driveways_2024,drcog_edge_of_pavement_polygons_2024}. The purpose of this product is to provide a larger set of surface-class labels derived from existing regional GIS data, complementing the smaller manually annotated semantic subset.

Because the DRCOG GIS layers and the INSIGHTS LiDAR point clouds were produced from different source data and collection dates, we first estimated a horizontal registration adjustment between the GIS polygons and the LiDAR data. We randomly selected 10 INSIGHTS tiles within the DRCOG coverage area that intersected all three GIS layers. For each selected tile, the sidewalk, driveway, and edge-of-pavement shapefiles were cropped to the tile footprint, reprojected to the native point cloud coordinate reference system, and imported into CloudCompare~\cite{cloudcompare}. The polygon vectors were converted to point clouds to support visual comparison with the LiDAR geometry. We then used the CloudCompare ``Align (point pairs picking)'' tool to manually select corresponding tie points between the GIS-derived features and the LiDAR point cloud. At least 15 tie-point pairs were selected per tile, with preference given to distinct corner features and other geometrically constrained locations to reduce ambiguity in point correspondence.

The alignment was restricted to horizontal translation in the easting and northing directions. We did not estimate vertical adjustments because the GIS layers are two-dimensional polygon products. For each of the 10 alignment tiles, we computed the translation required to align the GIS-derived point cloud to the LiDAR point cloud. We then averaged the tile-level translations to obtain a single global adjustment for the DRCOG GIS layers. The resulting adjustment shifted the GIS layers \SI{4.667}{\foot} west and \SI{0.113}{\foot} north relative to their original positions. The same global adjustment was applied to the sidewalk, driveway, and edge-of-pavement layers because visual inspection indicated that the three DRCOG products were consistently registered relative to one another.

After applying the horizontal adjustment, we classified LiDAR ground points using the adjusted GIS polygons. Each input point cloud was first processed with PDAL's Simple Morphological Filter (SMRF) to identify ground points. The SMRF parameters are expressed in the units of the point cloud, US survey feet, and were set to a cell size of \SI{3.28084}{\foot} (\SI{1}{\meter}), a window size of \SI{120}{\foot} (\SI{36.6}{\meter}), an elevation threshold of \SI{1.64042}{\foot} (\SI{0.5}{\meter}), a slope of 0.15, and a scalar of 1.25. Points classified as ground by this step were assigned class value 2, \texttt{Other Surface}. We then performed point-in-polygon tests against the adjusted DRCOG surface polygons and reclassified ground points intersecting the GIS layers. Sidewalk, driveway, and road-surface points were assigned LAS \texttt{Classification} values 64, 65, and 11, respectively, where 11 is the ASPRS code for road surface and 64--65 fall in the LAS user-defined range.

Where GIS polygons overlapped, labels were resolved using a fixed priority ordering: sidewalk $>$ driveway $>$ road. Thus, if a ground point intersected multiple adjusted GIS polygons, the point was assigned the highest-priority class among the intersecting polygons, with sidewalk taking precedence over driveway and road, and driveway taking precedence over road. Points that were classified as ground by SMRF but did not intersect any of the adjusted GIS polygons retained the \texttt{other ground} label. Non-ground points were not assigned GIS-derived surface labels.

We performed a qualitative validation pass on 10 additional randomly selected tiles after classification. These tiles were visually inspected to assess whether the globally shifted GIS polygons remained consistent with the LiDAR geometry outside the alignment sample. The inspection focused on common alignment and labeling failure modes: vehicles should not systematically appear on sidewalk labels; road extents should be consistent with the road cross-section and should not include curb or sidewalk areas; driveway polygons should connect plausibly to buildings or parcel access points; and sidewalk polygons should follow pedestrian surfaces and should not intersect vegetation or tree trunks. The outcome of that review is reported in Technical Validation.

\subsection*{Manual data annotation}
\label{subsub:data_annotation}

\subsubsection*{Stratified sampling for annotation selection}

The annotation subset was selected from the full INSIGHTS tile population using a hybrid strategy designed to balance diversity, transportation relevance, and limited annotation budget. The full dataset contains over 82{,}000 tiles, so exhaustive manual annotation was infeasible. Conversely, purely uniform random sampling would have produced an unbiased subset but would have inefficiently allocated annotation effort to many tiles with limited transportation infrastructure. We therefore combined stratified clustering, infrastructure-aware importance weighting, and a uniform random component.

We first assembled a tile-level table from three data sources. The first source was the MajorTOM Sentinel-2 embeddings dataset~\cite{EmbeddedMajorTOM}, which provided high-dimensional satellite-derived representations of scene appearance. The second source consisted of statistics derived from the LiDAR point clouds and USGS Annual NLCD land-cover products~\cite{USGS_Annual_NLCD_2024}, including elevation summaries and land-cover fractions. The third source consisted of OpenStreetMap-derived infrastructure metrics~\cite{OSM}, including road length, active transportation extent, rail presence, and bus infrastructure counts. Tiles were retained only if they were present across all required sources and did not contain flagged data-quality issues such as invalid embeddings.

To characterize scene heterogeneity, each tile was represented by four feature blocks: a one-hot encoding of the sortie identifier, a PCA-reduced representation of the satellite embedding, elevation summary statistics, and normalized land-cover fractions. Each block was standardized and scaled so that no single modality dominated the clustering objective. The resulting feature vectors were clustered with MiniBatch K-Means, which provided a computationally efficient coarse partitioning of the tile population into groups with related geographic, visual, and terrain characteristics.

Within this clustered space, we computed a scalar tile ``interestingness'' score from the infrastructure-related features from the OSM data source. Individual modality metrics were winsorized at the 95th percentile, that is, values above that percentile were clipped to it, to reduce sensitivity to extreme outliers, converted to percentile ranks, and combined using a weighted sum. This score was intended to increase the sampling probability of tiles containing transportation-relevant content while avoiding complete dependence on any single proxy feature.

The annotation budget was then allocated in two stages. First, budget was assigned across clusters in proportion to cluster-level aggregate interestingness, subject to a minimum allocation per cluster. This preserved representation across the clustered scene types while assigning more annotation effort to clusters containing more transportation-relevant features. Second, tiles were sampled without replacement within each cluster, with probabilities derived from a nonlinear transformation of the tile-level interestingness score. This retained stochasticity while biasing the sample toward infrastructure-rich tiles.

Finally, we reserved 20\% of the annotation budget for uniformly sampled tiles, stratified by sortie. The remaining 80\% was selected using the stratified clustering and importance-weighted procedure described above. The uniform component was included to reduce selection bias and maintain broader coverage of the dataset distribution, while the targeted component improved the likelihood that the annotated subset would contain transportation-relevant features.

\subsubsection*{Annotation workflow}

We used the Computer Vision Annotation Tool (CVAT) as the primary interface for 3D LiDAR annotation~\cite{cvat_2023}. CVAT was selected because it provided a browser-based, network-accessible environment with project and user management tools, which was important for a distributed annotation team spanning the Volpe National Transportation Systems Center, DRCOG, and CDOT. 

Each selected LAS tile was converted into a Point Cloud Data (PCD) representation compatible with CVAT's 3D point cloud viewer. We computed tile-level coordinate and attribute statistics using PDAL. Horizontal coordinates were centered using the tile bounding-box midpoint, vertical coordinates were centered using the mean elevation, and all three axes were uniformly scaled so that the largest spatial span of the tile measures 100 units. This preserved relative geometry while placing the point cloud in a numerically stable coordinate range for browser-based rendering.

Intensity values were normalized to $[0,1]$ and exported as a floating-point \texttt{intensity} field. This conversion was required because LAS intensity values are integer-valued and PDAL preserves LAS-style dimension names, whereas the CVAT point cloud viewer expects a lowercase floating-point \texttt{intensity} attribute.

Because the collection carries no per-point color and CVAT did not support dynamic recoloring of 3D points by arbitrary scalar attributes, we precomputed a height-based colorization for each tile. Elevation values were normalized per tile as
\[
Z_{\mathrm{norm}} = \frac{Z - Z_{\min}}{Z_{\max} - Z_{\min}},
\]
and mapped to RGB values using a fixed colormap. These colors were packed into the PCD \texttt{rgb} field so annotators could view relative height variation directly in CVAT. This approach bakes in the color ramp; the tool did not provide a way for annotators to interactively rescaling colors to emphasize local elevation differences.

For each selected tile, we generated contextual imagery to support interpretation. The LAS footprint was reprojected to EPSG:4326, and OpenStreetMap raster tiles covering the geographic bounding box were retrieved~\cite{OSM}. We also clipped intersecting satellite GeoTIFFs from Global Enhanced GEOINT Delivery imagery provided by our Department of Transportation sponsor~\cite{maxar_gegd}. The LiDAR tile footprint was overlaid on these contextual rasters so annotators could distinguish the actual point-cloud extent from the surrounding map or image background. This was useful because the contextual rasters were cropped to north--east--south--west geographic bounding boxes, whereas LiDAR footprints could be rotated or diagonal relative to those boxes.

We also generated a companion image containing the latitude and longitude of the tile center. Annotators could use these coordinates to cross-reference the scene in external tools such as Google Earth, including Street View and additional aerial imagery where available~\cite{google_earth}. These context images were not used as model inputs; they were provided only to support human interpretation during annotation.

Annotators were trained through a one-hour interactive tutorial led by a project lead. The tutorial introduced the CVAT interface, reviewed the class taxonomy, and demonstrated the annotation procedure on an example tile. During annotation, we maintained a GitHub Discussions page as a persistent forum for questions, guideline clarifications, and shared decisions. This provided a common record of annotation conventions across the distributed annotation team.

Selected tiles were annotated by project participants using the CVAT interface. After annotation, CVAT cuboids were converted into point-level labels. For each tile, cuboids exported in the Datumaro annotation format were matched to the corresponding PCD file, points were transformed into each cuboid's local coordinate frame, and points falling inside the cuboid were assigned the corresponding class. Overlapping cuboids were resolved using a deterministic class-priority ordering. The resulting labeled PCD files retain the normalized point attributes and include a scalar \texttt{Classification} field.

\subsubsection*{Annotation quality-control review}

After the initial annotation pass, all candidate manually annotated tiles were reviewed and assigned a tile-level QC tier. The purpose of this review was to distinguish tiles suitable for evaluation from tiles that were useful only as auxiliary noisy labels, tiles that required major reworking, and tiles that contained no features of interest. Reviewers inspected the point-level labels in relation to the LiDAR geometry and recorded free-text notes describing observed failure modes, affected classes, and, where applicable, classes that appeared acceptable despite other issues in the same tile.

The QC review used five tiers. Tier~0 denotes tiles that were confirmed to be empty of the released features of interest. Tier~1 denotes curated evaluation tiles for which the reviewer estimated that at least 90\% of labeled points were correct and at least 90\% of true points belonging to the relevant classes were recalled. Tier~2 denotes auxiliary tiles with known caveats, but with estimated precision and recall of at least 75\%. Tier~3 denotes tiles that contain substantial annotation defects and would require major reworking before use as point-level labels. Tier~4 denotes tiles that were essentially unannotated or otherwise unusable as labeled data. The final QC inventory contained 8 Tier~0 tiles, 31 Tier~1 tiles, 24 Tier~2 tiles, 36 Tier~3 tiles, and 7 Tier~4 tiles.

The QC notes distinguish several recurring annotation failure modes. We use \textit{selection-geometry issues} to describe cases where the annotation cuboid or selecting polygon does not match the intended feature geometry. This category includes boundary, alignment, extent, and clipping problems: the selection may omit part of the target feature, include points outside the target feature, or intersect nearby objects such as vehicles, foliage, ground, or adjacent infrastructure. We use \textit{continuity issues} to describe cases where a class that should form a continuous feature, such as a road surface, trail, sidewalk, or guardrail, contains gaps in the point labels. In this workflow, continuity issues often arise from cuboid orientation or placement errors, especially when a cuboid is not aligned with the pitch or roll of a surface. Repeated partial intersections can produce a stripe-like pattern in the point labels. Small gaps between adjacent cuboids are also recorded as continuity issues when they interrupt an otherwise continuous feature. We use \textit{missed detections} to describe visible features of interest that were not annotated, and \textit{misclassification issues} to describe points or objects assigned to the wrong semantic class.

The released QC metadata preserve both the original free-text notes and structured issue fields. For each issue type, the corresponding metadata field is empty if the issue was not noted, takes the value \texttt{true} if the issue was noted generically, or contains a list of parent or child class names when the note identified affected classes. The \texttt{noted\_ok\_classes} field records classes that were explicitly described as acceptable, OK, clean, serviceable, or otherwise usable in tiles that had other known issues. This field is non-exhaustive: an empty value does not imply that no classes are usable, only that no class-specific positive assessment was recorded during QC. The issue fields are also non-exhaustive because the QC process was designed to identify enough evidence to assign a tier, not to produce a complete per-class audit of every tile.

Based on this QC review, the released manual-label files include Tier~1 and Tier~2 tiles. Tier~1 tiles define the curated evaluation subset. Tier~2 tiles are released as auxiliary labels for training, semi-supervised learning, noisy-label robustness studies, and qualitative analysis. Tier~0 tiles are retained in the metadata as confirmed empty tiles and may be used as negative controls. Tier~3 and Tier~4 label files are excluded from the manual-label release because their annotations were judged likely to mislead downstream users without substantial rework.

\section*{Data Records}

\subsection*{Released data products}
\label{sub:released-data-products}

The INSIGHTS release is organized into three complementary data products that differ in scope, label provenance, and intended use. We distinguish these products explicitly because the processed LiDAR corpus, GIS-derived surface labels, and manually annotated semantic labels should not be interpreted as having the same semantic coverage, spatial extent, or validation status. Table~\ref{tab:insights-data-products} gives the location and scope of each.

\begin{table}[htbp]
\centering
\caption{INSIGHTS data products. The products share a common geospatial organization where applicable, but differ in scope, label provenance, validation status, and recommended use.}
\label{tab:insights-data-products}
\small
\begin{tabularx}{\linewidth}{@{}p{0.25\linewidth} p{0.25\linewidth} X@{}}
\toprule
\textbf{Product} & \textbf{Location} & \textbf{Description} \\
\midrule
\pathurl{INSIGHTS-LiDAR}
& \pathurl{s3://arpa-i-insights/lidar/v1}
& Processed airborne LiDAR point cloud tiles and associated tile-level metadata. This product is the primary geometric data record and supports visualization, geospatial analysis, derived-product generation, and large-scale point cloud learning. \\
\midrule
\pathurl{INSIGHTS-GIS-Surface-Labels}
& \pathurl{s3://arpa-i-insights/labels/gis-surface/v1}
& Surface labels derived from external GIS layers. This product provides broader but lower-provenance labels for mapped transportation surface classes, such as roads, sidewalks, driveways, or related surfaces where source GIS layers are available. These labels are intended for weak supervision, large-area surface analysis, and comparison with agency GIS records rather than as manually verified ground truth. \\
\midrule
\pathurl{INSIGHTS-Manual-Semantic-Labels}
& \pathurl{s3://arpa-i-insights/labels/manual-semantic/v1}
& QC-stratified human-annotated point-level semantic labels for selected transportation-oriented surface and roadside infrastructure classes. Tier~1 tiles define the curated evaluation subset; Tier~2 tiles are provided as auxiliary labels with caveats; Tier~0 tiles are documented as confirmed empty; and Tier~3--4 labels are excluded from release. The product includes labeled point cloud files for released tiers, tile-level QC metadata, class definitions, and supporting metadata. \\
\bottomrule
\end{tabularx}
\end{table}

This product organization separates source geometry from derived labels and preserves the provenance of each semantic product. The GIS-derived labels provide broader spatial coverage for surface classes that can be inferred from existing vector data, but their accuracy is bounded by the source GIS layers, as detailed in that product's subsection below. The manually annotated labels provide higher-provenance labels for a smaller subset, but are intentionally released with QC-tier metadata because annotation quality varies by tile and class. Users should therefore select manual labels according to the intended task: Tier~1 for primary evaluation, Tier~2 for auxiliary training or noisy-label experiments, and Tier~0 for negative-control use cases.

\subsubsection*{INSIGHTS-LiDAR}
\label{sub:insights-lidar}

\begin{figure}[htbp]
    \centering
    \begin{subfigure}[t]{0.8\linewidth}
        \centering
        \includegraphics[width=\linewidth]{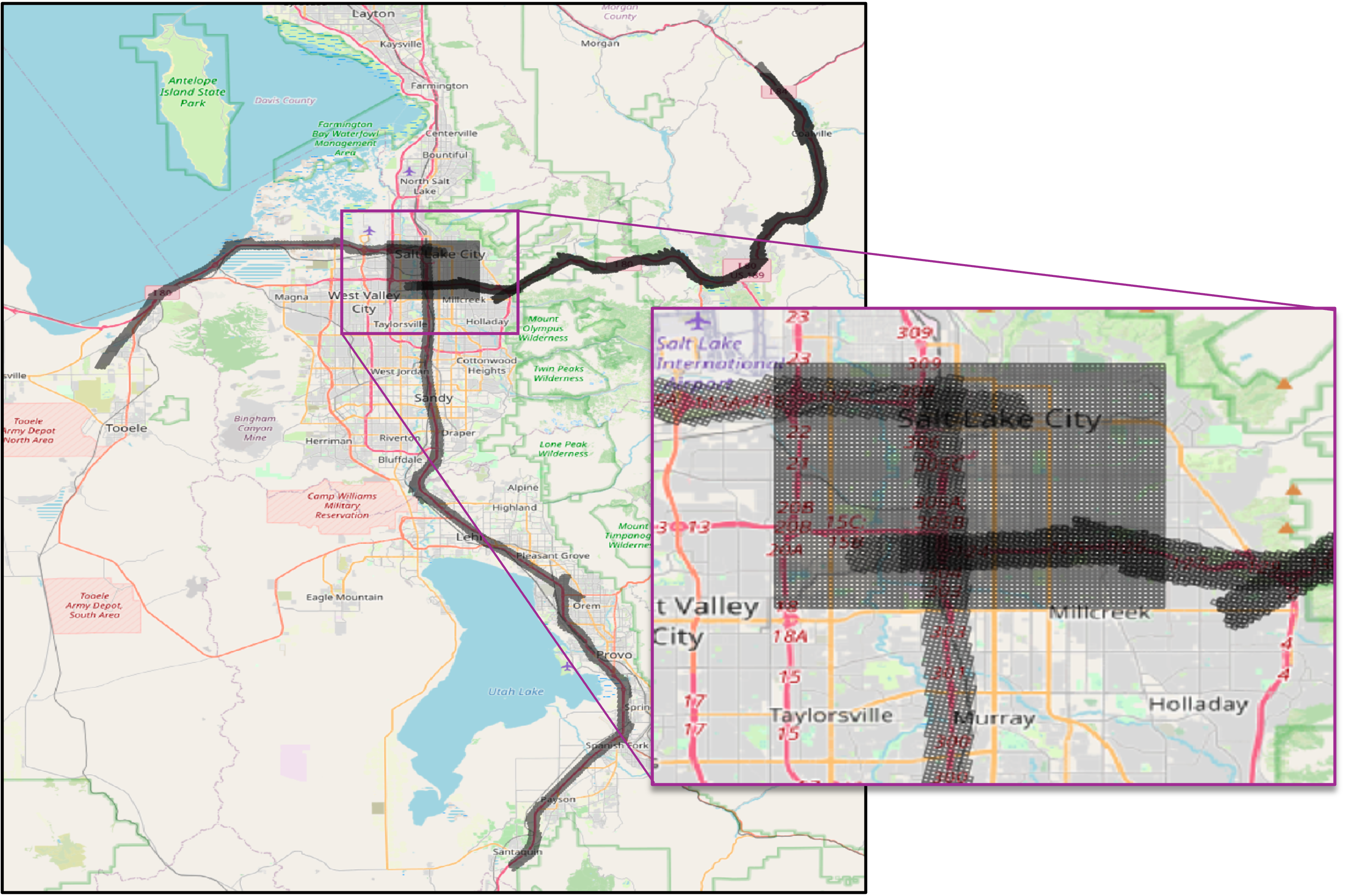}
        \caption{Salt Lake City metro area}
        \label{fig:SLC_footprint}
    \end{subfigure}
    \hfill
    \begin{subfigure}[t]{0.8\linewidth}
        \centering
        \includegraphics[width=\linewidth]{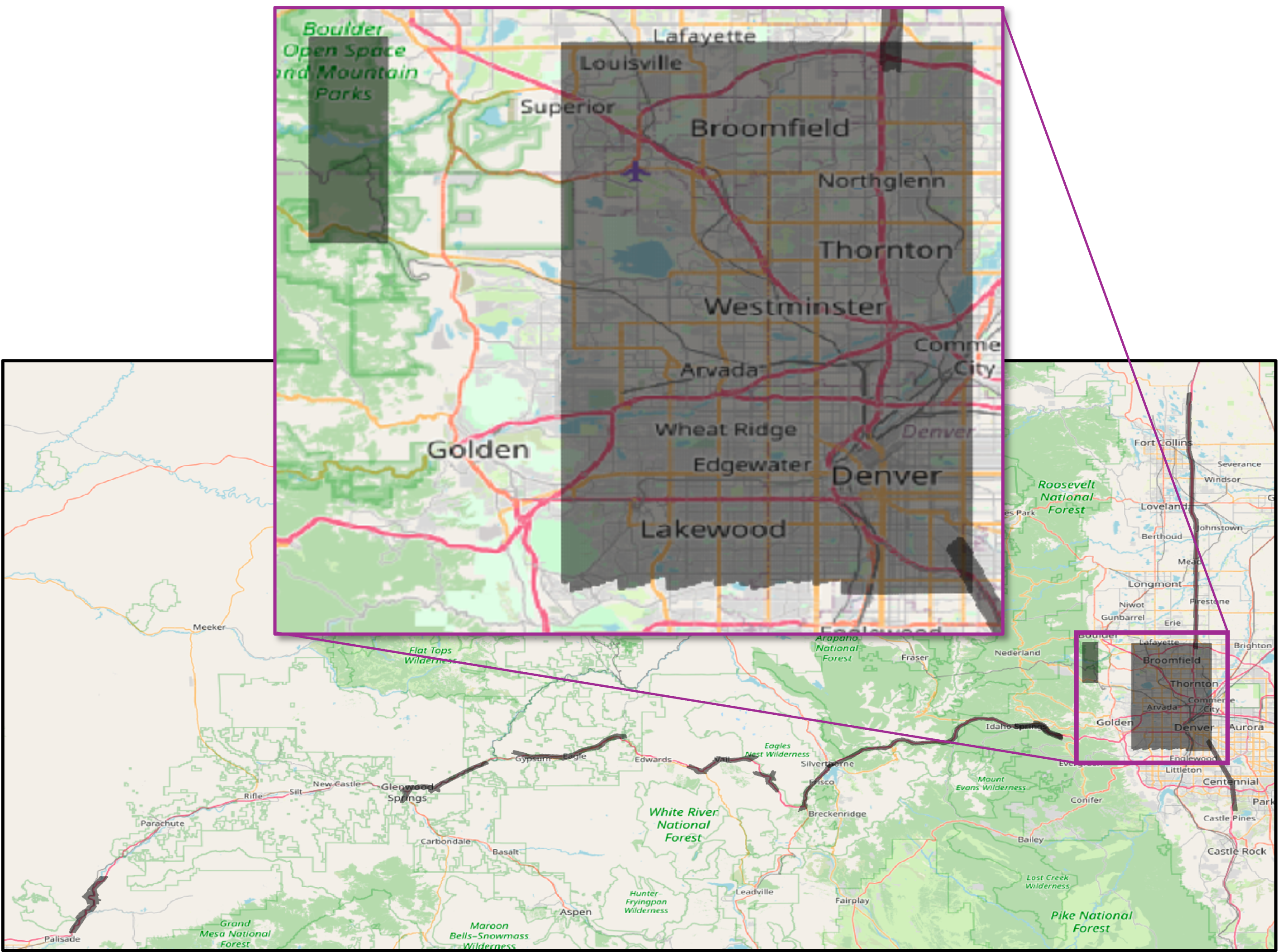}
        \caption{Denver metro area}
        \label{fig:Denver_footprint}
    \end{subfigure}
    \caption{Dataset footprint in the Salt Lake City (a) and Denver (b) metro areas. Coverage spans both urban cores and surrounding transportation corridors, with insets highlighting detailed coverage in downtown regions.}
    \label{fig:dataset_footprint}
\end{figure}

The \texttt{INSIGHTS-LiDAR} product contains the processed airborne LiDAR tiles and associated metadata. The dataset spans the Salt Lake City, Utah and Denver, Colorado metropolitan areas, including urban cores and surrounding transportation corridors. Outside of Salt Lake City, the dataset captures the I80 freeway running east--west through the city, as well as the I15 freeway leading south out of the city. Outside of Denver, the dataset captures several sections of I70 to the west, I25 running north--south, and a portion of the Front Range mountain region northwest of the city. Figure~\ref{fig:dataset_footprint} illustrates the full footprint of the dataset, for Salt Lake City in Figure~\ref{fig:SLC_footprint} and for Denver in Figure~\ref{fig:Denver_footprint}.

The release comprises 17 sorties. The total area coverage of \texttt{INSIGHTS-LiDAR} is \SI{1610.5}{\square\kilo\meter} summed over the footprints of its 82{,}429 spatial tiles. The product contains more than 140 billion points, corresponding to an average nominal point density of approximately \SI{87.0}{\points\per\square\meter}.

Sorties overlap spatially, so a given location may fall within tiles from more than one sortie. Overlapping tiles are not duplicates: they are independent looks at the same ground, acquired at different times and viewing geometries, and the release retains them separately rather than merging them into a composite. Two coverage figures follow from this, and they answer different questions. Summed over tile footprints the release covers \SI{1610.5}{\square\kilo\meter}, and dividing the total point count by that area gives the \SI{87.0}{\points\per\square\meter} quoted above, which is a per-tile density: the sampling a user should expect within any single tile. Dissolving the footprints into a single extent gives \SI{1463.2}{\square\kilo\meter} of unique ground, with \SI{134.5}{\square\kilo\meter}, or 9.2\% of that unique extent, covered by more than one sortie. The difference between the summed and unique figures, \SI{147.3}{\square\kilo\meter}, is larger than the multiply-covered ground because it counts twice-over the \SI{11.5}{\square\kilo\meter} seen by three or more sorties. Dividing the total point count by the unique extent gives \SI{95.8}{\points\per\square\meter}, the average nominal density across the full spatial extent of the release. The per-tile figure is the appropriate one for reasoning about an individual tile or for comparison with datasets distributed as single-look tiles; the extent-wide figure reflects the additional independent sampling available where sorties overlap.

The public release is available under \pathurl{s3://arpa-i-insights/lidar/v1}. Point cloud data files are found under the prefix \pathurl{s3://arpa-i-insights/lidar/v1/data}, and are provided in three forms. Tile-level compressed COPC LAZ is the default, tile-level uncompressed LAS is retained for provenance and for tools without COPC support, and each sortie is additionally published whole as a single unified COPC LAZ file at \pathurl{{sortie}/Dissemination/L3_unified_copc/{sortie}.copc.laz}, holding that sortie's returns in one spatially indexed octree rather than split across the tiling grid. The unified files are large---the largest, \texttt{DRCOG}, is approximately \SI{297}{\giga\byte}---and are not indexed in the GeoParquet or STAC records, which describe the tile-level products only. Data are organized into one sub-prefix per sortie. Each is named after its target area, with an alphanumeric suffix where several sorties covered different parts of the same freeway---for example \texttt{SLC}, \texttt{DRCOG}, or \texttt{I80P1}. Some areas were covered by more than one sortie.

Per-point attributes in the released tiles are limited to geometry and intensity. The tiles are written as LAS 1.4 with point data record format 7, so the standard LAS fields are structurally present, but only the coordinates and \texttt{Intensity} carry information: \texttt{GPS Time}, \texttt{Scan Angle}, \texttt{Point Source ID}, and \texttt{User Data} are zero-filled, and \texttt{Return Number} and \texttt{Number of Returns} are uniformly 1 because the L3 products are aggregated coincidence-processed points rather than discrete multi-echo returns. Point data record format 7 also carries red, green, and blue fields, but these are zero-filled: INSIGHTS is an intensity-only collection with no co-registered imagery fused into the point records, so height and intensity are the only per-point quantities available for visualization or as model input features. \texttt{Classification} is likewise zero throughout \texttt{INSIGHTS-LiDAR}; no ground or semantic classification is distributed with this product, and the two label products described below are the only sources of per-point class information in the release.

To support tile-level discovery, we provide a static STAC catalog~\cite{ogc2025stac} and a GeoParquet index~\cite{geoparquet2024spec}. The STAC catalog provides interoperable per-tile metadata and asset references for STAC-compliant viewers, while the GeoParquet index provides a compact tabular representation for geospatial filtering and batch analysis. A typical workflow is to load the GeoParquet index with a geospatial dataframe library, filter tile footprints against a spatial region of interest, optionally refine the selection using attributes such as sortie, acquisition date, point count, or elevation statistics, and then retrieve only the selected point cloud assets.

Each GeoParquet row corresponds to one LiDAR tile and includes identifiers such as \texttt{id}, \texttt{sortie}, and \texttt{tile\_id}; acquisition metadata such as \texttt{datetime}; point-cloud metadata such as \texttt{pc:count} and \texttt{pc:type}; coordinate reference system fields including \texttt{proj:epsg} and \texttt{proj:bbox}; elevation summary statistics including \texttt{elevation:min}, \texttt{elevation:max}, \texttt{elevation:median}, and \texttt{elevation:mean}; geographic bounds through \texttt{bbox}; tile footprints in EPSG:4326; and direct asset pointers. These metadata fields allow users to select data by region, sortie, acquisition time, coordinate reference system, point count, elevation range, or other tile-level attributes before accessing the corresponding point cloud files. The LiDAR tiles are provided in multiple formats and available via both \texttt{https} and \texttt{s3} endpoints; the \pathurl{https_path} and \pathurl{s3_path} columns correspond to the respective paths for the default COPC LAZ representation of the data, while \pathurl{las_https_path} and \pathurl{las_s3_path} point to the corresponding LAS files retained for provenance and for tools that do not support COPC LAZ.

The GeoParquet index stores one geometry per LiDAR tile. These geometries represent the nominal spatial footprints produced by the tiling scheme and are intended for spatial discovery, filtering, and tile-level indexing. They should not be interpreted as the exact convex hull or occupied area of the point returns. In particular, tiles along the edge of a collection may intersect the nominal tiling grid only partially, so the point cloud may occupy only a subset of the indexed footprint. Similarly, tiles over open water may contain reduced return density or voids because water surfaces produce fewer usable LiDAR returns due to absorption.

\begin{figure}[htbp]
    \centering
    \begin{subfigure}[t]{0.38\linewidth}
    \includegraphics[width=\textwidth]{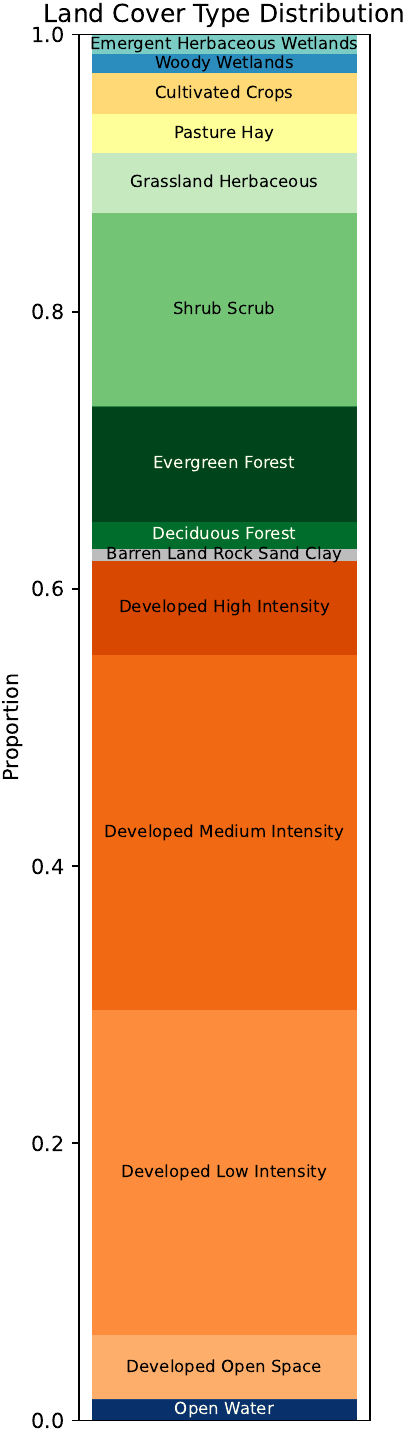}
    \caption{Land cover distribution}
    \label{fig:land_cover_stats}
    \end{subfigure}
        \begin{subfigure}[t]{0.38\linewidth}
    \includegraphics[width=\textwidth]{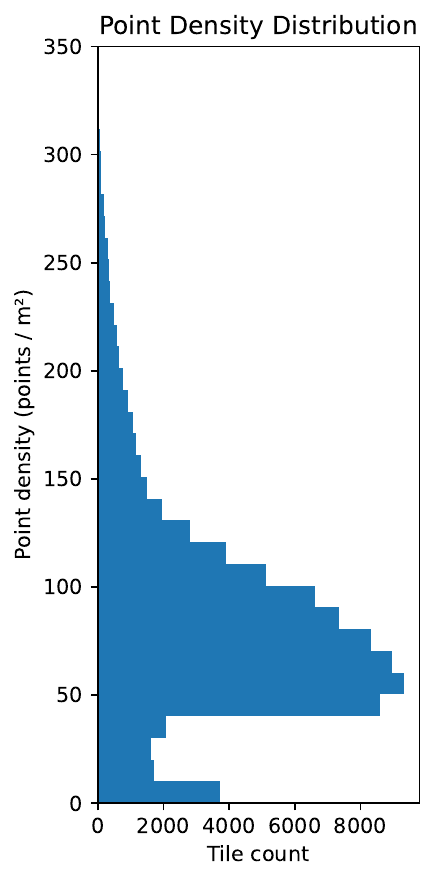}
    \caption{Point density distribution}
    \label{fig:point_density_histogram}
    \end{subfigure}
    \caption{(a) shows the land cover distribution across the dataset extent, illustrating the diversity of surface types represented, including varying levels of development, agricultural land, and natural vegetation and wetlands. (b) illustrates the distribution of point densities per tile across the dataset. }
    \label{fig:dataset_characterization}
\end{figure}

Land cover across the dataset footprint, quantified from the USGS Annual NLCD~\cite{USGS_Annual_NLCD_2024}, spans developed, forested, vegetated, agricultural, wetland, barren, and open-water classes. Figure~\ref{fig:dataset_characterization} characterizes the release in these terms, with the land-cover distribution in Figure~\ref{fig:land_cover_stats}. The majority (about 3/5) of the dataset represents developed land, with low, medium, and high intensity development all well represented. Beyond developed land, there are significant fractions of the dataset representing forest (both evergreen and deciduous), low-lying vegetation (grassland and shrub), as well as agricultural use (pasture and cultivated crops). A small remainder represents wetlands, barren land, and open water.

Figure~\ref{fig:point_density_histogram} illustrates the distribution of nominal point densities across tiles, as computed by number of points per tile divided by the footprint area of the tile. A large majority of tiles have point densities between 50--\SI{150}{\points\per\square\meter}. A small fraction of tiles have high point densities above \SI{150}{\points\per\square\meter}, including a few above \SI{300}{\points\per\square\meter}. Another small fraction have much lower point densities <\SI{50}{\points\per\square\meter}, including a small peak in the 0--\SI{10}{\points\per\square\meter} bin. For most low-density tiles the low value is an artifact of how nominal density is computed, since tiles at the edge of the collection may not fill their full footprint; more details are given under \emph{Point density and coverage consistency}.

\subsubsection*{INSIGHTS-GIS-Surface-Labels}
\label{sub:insights-gis-surface-labels}

The \texttt{INSIGHTS-GIS-Surface-Labels} product contains surface labels derived from external GIS layers. This product is intended to provide broader spatial coverage for transportation surface classes that are represented in available vector data. In the current release, these labels are derived from DRCOG GIS data over the corresponding coverage area. Candidate GIS layers are reprojected into the LiDAR tile coordinate reference system, spatially aligned to the LiDAR data, and intersected with the point cloud tiles. Points falling within a mapped surface geometry are assigned the corresponding surface class.

Every released point carries a class, and this product uses two distinct background values. Returns that the morphological ground filter did not accept as ground---predominantly vegetation, buildings, and roadside infrastructure, none of which this product labels---take the value 1, \texttt{Unclassified}. Ground returns that fall outside every source polygon take the value 2, \texttt{Other Surface}. The value 0 is not used, so the background value in this product is 1, whereas it is 0 in \texttt{INSIGHTS-Manual-Semantic-Labels}: a further reason to map \texttt{Classification} codes through the relevant class map before combining the two label products. The released classes are listed in Table~\ref{tab:gis-surface-classes}, and the authoritative machine-readable definitions are published alongside the data as \texttt{class-map.metadata.json}, validated by the same JSON Schema used for the manual-semantic class map.

\begin{table}[htbp]
\centering
\caption{\texttt{INSIGHTS-GIS-Surface-Labels} classes. Class IDs are LAS \texttt{Classification} values. Codes 1, 2, and 11 reuse the corresponding ASPRS classes; 64 and 65 fall in the LAS user-defined range, 64--255. These codes are specific to this product and differ from those used by \texttt{INSIGHTS-Manual-Semantic-Labels}, which assigns 64 and 65 to traffic signals and light poles and labels sidewalks 71. The authoritative machine-readable definition is released alongside the data as \texttt{class-map.metadata.json}.}
\label{tab:gis-surface-classes}
\small
\begin{tabularx}{\linewidth}{@{}l r l X@{}}
\toprule
\textbf{Class name} & \textbf{Class ID} & \textbf{Code source} & \textbf{Description} \\
\midrule
\texttt{Unclassified} & 1 & ASPRS & Background class; non-surface returns, meaning every point the morphological ground filter did not accept as ground. \\
\texttt{Other Surface} & 2 & ASPRS & Ground or other traversable surface returns falling outside every source road, sidewalk, and driveway polygon. \\
\texttt{Road} & 11 & ASPRS & Surface returns within a planimetric edge-of-pavement polygon: vehicular travel lanes and the paved roadway carrying them. \\
\texttt{Sidewalk} & 64 & user-defined & Surface returns within a planimetric sidewalk polygon: pedestrian walkways, typically parallel to a road. \\
\texttt{Driveway} & 65 & user-defined & Surface returns within a DRCOG planimetric driveway polygon. Scope is inherited from that layer, which models driveways in a principally residential sense and does not represent commercial or structured-parking access; it is therefore narrower than the equivalently named manual class, code 72. \\
\bottomrule
\end{tabularx}
\end{table}

The GIS-derived labels differ from the manually annotated labels in both semantic scope and provenance. They are limited to surface classes that can be inferred from available GIS records and do not include small roadside infrastructure objects such as traffic signals, light poles, utility boxes, guardrails, barriers, or power lines. Their accuracy depends on the completeness, spatial accuracy, temporal currency, and semantic definitions of the source GIS data, as well as the registration agreement between the GIS layers and the LiDAR point cloud. As a result, this product is most appropriate for weakly supervised learning, large-area exploratory analysis, surface-class pretraining, and comparison with agency map products. It should not be treated as manually verified point-level ground truth.

These data are available at \pathurl{s3://arpa-i-insights/labels/gis-surface/v1} and cover 37{,}495 tiles, drawn from the \texttt{DRCOG} and \texttt{I25S2} sorties only, since those are the sorties intersecting the DRCOG planimetric coverage. They are provided as COPC LAZ files, written as LAS 1.4 with point data record format 7 and, unlike the manually annotated tiles, retaining the projected coordinate reference system of the source LiDAR.

A GeoParquet index at \pathurl{index/gis-surface-labels-index.geoparquet} carries one row per labeled tile, following the same access pattern as the LiDAR index. Each row provides the identifiers \texttt{id}, \texttt{sortie}, and \texttt{tile\_id}; the acquisition \texttt{datetime}; point-cloud metadata \texttt{pc:count} and \texttt{pc:type}; coordinate reference fields \texttt{proj:epsg} and \texttt{proj:bbox}; elevation summary statistics \texttt{elevation:min}, \texttt{elevation:max}, \texttt{elevation:median}, and \texttt{elevation:mean}; the tile footprint in EPSG:4326 together with \texttt{bbox}; and the \pathurl{https_path} and \pathurl{s3_path} pointers to the labeled COPC LAZ asset.

\subsubsection*{INSIGHTS-Manual-Semantic-Labels}
\label{sub:insights-manual-semantic-labels}

The \texttt{INSIGHTS-Manual-Semantic-Labels} product contains the QC-stratified human-annotated semantic segmentation subset. Unlike the GIS-derived surface labels, the manual labels include both transportation surface classes and roadside infrastructure classes under the stakeholder-informed INSIGHTS semantic hierarchy. The release is available under \pathurl{s3://arpa-i-insights/labels/manual-semantic/v1}. The product includes labeled point cloud files for released tiers, a tile-level QC metadata table, class definitions, and supporting metadata needed to reproduce the curated evaluation subset and to identify auxiliary labels with known caveats.

\begin{figure}
    \centering
    \includegraphics[width=\textwidth]{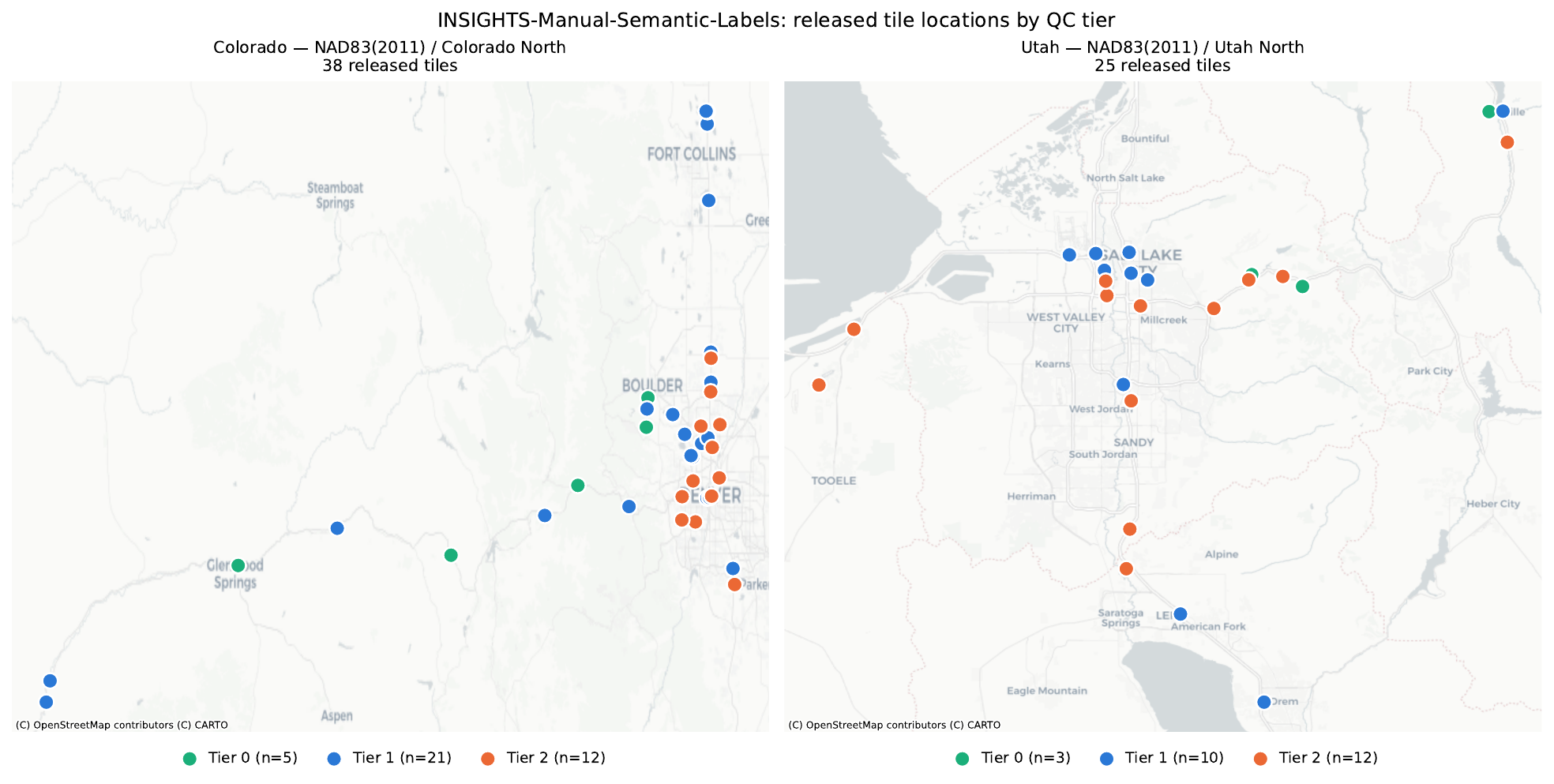}
    \caption{Locations of the 55 released manually annotated tiles, Tier~1 and Tier~2, together with the 8 Tier~0 tiles documented as confirmed empty, colored by QC tier. The two metropolitan regions are shown separately because they use different projected coordinate reference systems. Released tiles are distributed across urban cores, suburban areas, and the interstate corridors.}
    \label{fig:manual_label_tiles}
\end{figure}

Labeled tiles are published individually as COPC LAZ and, for bulk retrieval, as a single archive. A GeoParquet index at \pathurl{index/manual-semantic-labels-index.geoparquet} carries one row per released tile, following the same access pattern as the LiDAR and GIS-surface indexes. Alongside the asset URLs and the tile footprint, each row carries the QC tier and structured issue fields, the per-class point counts summarized in Table~\ref{tab:class_points}, the parameters needed to restore projected coordinates (described below), and a pointer to the unlabeled source tile. Publishing per-class counts in the index allows tiles to be selected by class content without opening any point clouds.

Because this index carries more per-tile information than the other two, its full column list is published with the index itself rather than enumerated here; it covers tile identity and asset paths, footprint geometry and projected bounds, point counts and density, per-class labelled-point counts, QC tier and QC issue fields, and the per-tile parameters needed to invert the annotation normalization.

Released label tiles are distributed in the normalized coordinate frame used for annotation rather than in projected coordinates, so that they are directly usable as machine-learning inputs. Each tile is translated so that the center of its footprint is the origin and its mean elevation is zero, and all three axes are then scaled uniformly so that the longest spans 100 units; consequently the files carry no coordinate reference system. Because the normalization is a similarity transform, it inverts exactly, and the per-tile scale and offsets are published in the label index. As such, projected coordinates in EPSG:6430 or EPSG:6626 can be recovered by a single affine transform. Round-trip agreement is limited only by the 0.01-unit coordinate quantization of the normalized tiles, under \SI{0.05}{\foot} for a typical tile. Point geometry and \texttt{Classification} are preserved by annotation, but the remaining per-point dimensions are not. GPS time, return numbers, scan angle, and point source ID are zero-filled. Intensity is not zero-filled but is nonetheless unusable as a radiometric measurement: the annotation tool required intensity normalized to $[0,1]$, and writing those values back into the integer LAS \texttt{Intensity} field collapsed them to 0 or 1, discarding the original dynamic range. All of these dimensions should be read from the unlabeled source tile, which contains the same points with the original values intact.

\begin{figure}
    \centering
    \includegraphics[width=\textwidth]{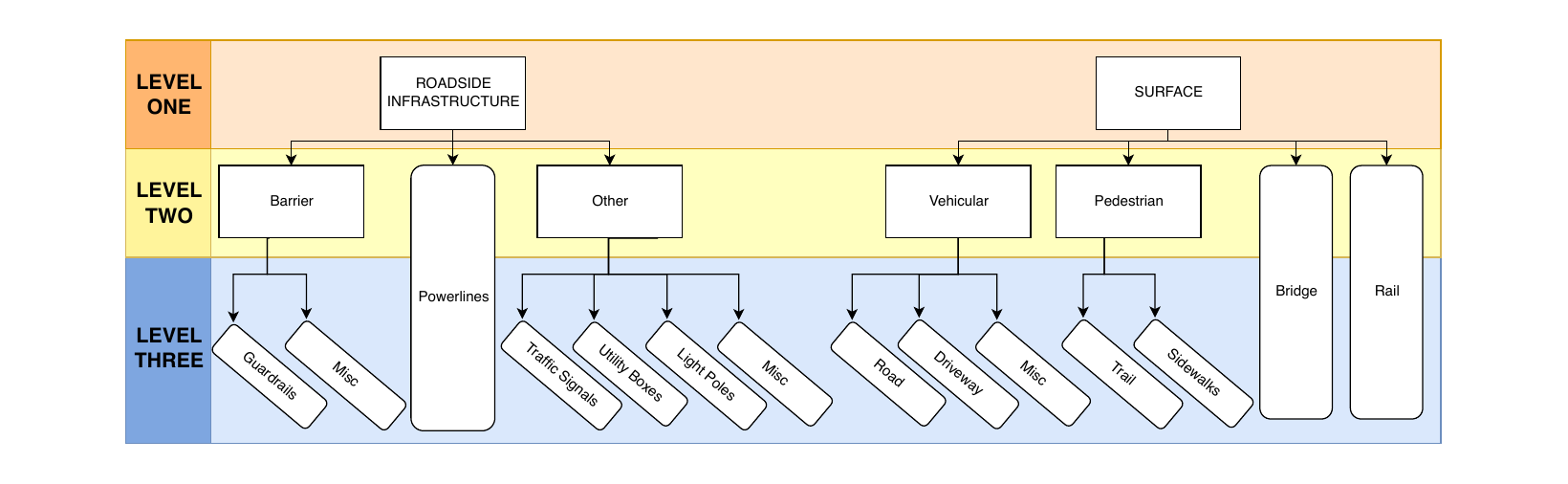}
    \caption{Semantic hierarchy for the released manual-label taxonomy. The hierarchy separates roadside infrastructure and surface assets, and further distinguishes transportation-relevant classes such as traffic signals, power lines, light poles, utility boxes, guardrails, miscellaneous barriers, trails, sidewalks, driveways, bridge surfaces, rail surfaces, road surfaces, and miscellaneous surfaces.}
    \label{fig:level_diagram}
\end{figure}

The manual annotation taxonomy was developed through engagement with transportation stakeholders. The released class set includes an unlabeled/background value and 14 semantic classes, defined in Table~\ref{tab:manual-label-classes} and arranged in the hierarchy of Figure~\ref{fig:level_diagram}: these span roadside infrastructure such as traffic signals, power lines, light poles, and utility boxes; barriers such as guardrails; and surfaces such as trails, sidewalks, driveways, bridges, rail, and roads. These classes are intended to capture transportation-relevant semantics that are visible in airborne LiDAR and not generally available in existing public airborne LiDAR benchmarks with the same level of transportation-specific detail.

Labels are stored in the LAS \texttt{Classification} dimension using ASPRS-compatible codes: classes with an ASPRS equivalent reuse the standard code, and the remainder occupy the LAS user-defined range. Class identifiers, definitions, and the taxonomy hierarchy are released as a machine-readable sidecar, \texttt{class-map.metadata.json}, published beside each label product's data. A single JSON Schema validates the class maps of both label products; it is published at \pathurl{s3://arpa-i-insights/labels/schemas/class-map.schema.json}, which is the identifier the class-map documents declare, with identical copies mirrored beside each class map.

Class maps are versioned along two independent axes, because the questions they answer are different. \texttt{schema\_version} identifies the document format, and tells a consumer whether their parser can read the file; \texttt{content\_version} identifies the taxonomy itself, and tells a consumer whether the meaning of their labels has changed. The second follows semantic versioning with the interpretation that matters for already-published data: a MAJOR change alters the meaning of a code, or removes or renumbers a class, and therefore invalidates the interpretation of point clouds already released, so it requires a new data-product version rather than republication in place; a MINOR change adds a class while leaving existing codes untouched; and a PATCH change clarifies a definition without changing its meaning. Only a MAJOR change requires consumers to revisit data they have already processed.

Both class maps and both schema versions are also published immutably, so an archived class map remains resolvable and validatable against the format it was published under; each revision is accompanied by a \texttt{CHANGELOG.md} recording what changed. The layout of those immutable paths is documented in the repository.

\begin{table}[htbp]
\centering
\caption{Manual semantic-label classes. Class IDs are LAS \texttt{Classification} values. Where the ASPRS standard defines an equivalent class its code is reused, so that standards-aware tools interpret the labels correctly; the remaining classes take codes from the LAS user-defined range, 64--255. The authoritative machine-readable definition is released alongside the data as \texttt{class-map.metadata.json}.}
\label{tab:manual-label-classes}
\small
\begin{tabularx}{\linewidth}{@{}l r l X@{}}
\toprule
\textbf{Class name} & \textbf{Class ID} & \textbf{Code source} & \textbf{Description} \\
\midrule
\texttt{Unclassified} & 0 & ASPRS & Background class; points without a released feature-of-interest label. \\
\texttt{Infrastructure/Traffic Signal} & 64 & user-defined & Signal heads, poles, mast arms, and pedestrian signal units used to control vehicle or pedestrian traffic. \\
\texttt{Infrastructure/Power Line} & 14 & ASPRS & Overhead electrical distribution or transmission lines, including suspended cables and supporting cross-arms. \\
\texttt{Infrastructure/Light Pole} & 65 & user-defined & Streetlights or area lighting poles, including the pole and luminaire arm. \\
\texttt{Infrastructure/Utility Box} & 66 & user-defined & Ground- or pedestal-mounted cabinets for electrical, telecom, or signal control equipment. \\
\texttt{Infrastructure/Misc} & 67 & user-defined & Other infrastructure assets, such as communication towers and standalone utility poles. \\
\texttt{Infrastructure/Barrier/Guardrail} & 68 & user-defined & Metal or concrete roadside safety barriers designed to redirect vehicles. \\
\texttt{Infrastructure/Barrier/Misc} & 69 & user-defined & Other barrier types, such as fences, retaining walls, noise barriers, and bollards. \\
\texttt{Surface/Pedestrian/Trail} & 70 & user-defined & Unpaved or minimally improved paths for pedestrian or recreational use. \\
\texttt{Surface/Pedestrian/Sidewalk} & 71 & user-defined & Pedestrian walkways parallel to roads, and shared-use paths physically separated from roadways. \\
\texttt{Surface/Vehicular/Driveway} & 72 & user-defined & Short vehicular access paths connecting buildings or parking areas to roads. \\
\texttt{Surface/Vehicular/Bridge} & 17 & ASPRS & Deck surface of an elevated structure carrying a road, path, or rail line over another feature. \\
\texttt{Surface/Vehicular/Rail} & 10 & ASPRS & Railroad track surfaces, including rails and ties forming the active track bed. \\
\texttt{Surface/Vehicular/Road} & 11 & ASPRS & Vehicular travel lanes, typically paved, including asphalt or concrete roadbeds. \\
\texttt{Surface/Vehicular/Misc} & 73 & user-defined & Other vehicle-traversable surfaces, such as parking lots and plazas. \\
\bottomrule
\end{tabularx}
\end{table}

Rather than distributing the manual labels as a conventional fixed train/validation/test benchmark, we distribute them with tile-level QC tiers. This reflects the fact that dense 3D cuboid-based annotation can produce spatially structured errors, especially for low-relief surfaces, curvilinear infrastructure, occluded objects, and small roadside assets. The QC tier definitions and counts are summarized in Table~\ref{tab:manual-qc-tiers}. Tier~1 tiles form the curated evaluation subset. Tier~2 tiles are released as auxiliary labels with caveats. Tier~0 tiles are confirmed empty of the released features of interest and are useful as negative controls. Tier~3 and Tier~4 label files are not released.

\begin{table}[htbp]
\centering
\caption{Manual annotation QC tiers. Areas are the summed footprint polygons, each released tile occupying a full \SI{139.96}{\meter} footprint; note that these differ from the axis-aligned \texttt{proj:bbox} extents recorded in the index, which for the sorties whose tiling grid is rotated overstate the occupied area by up to a quarter; labeled-point counts are the number of points carrying a non-background class. Tier~3 and Tier~4 label files are not released, so no labeled-point counts are reported for them, but their footprints are included for completeness. Tier~0 tiles carry no labeled points, so the labeled-area figure quoted elsewhere in this manuscript covers the 55 released Tier~1 and Tier~2 tiles only.}
\label{tab:manual-qc-tiers}
\small
\begin{tabularx}{\linewidth}{@{}l r r r X@{}}
\toprule
\textbf{Tier} & \textbf{Tiles} & \textbf{Area (\si{\square\kilo\meter})} & \textbf{Labeled points} & \textbf{Recommended use} \\
\midrule
Tier~0: confirmed empty & 8 & 0.1567 & 0 & Negative-control tiles confirmed to contain no released features of interest. \\
Tier~1: curated evaluation & 31 & 0.6073 & 9{,}459{,}896 & Primary metric reporting and qualitative evaluation. Estimated label precision and recall are at least 90\% at the tile level. \\
Tier~2: auxiliary with caveats & 24 & 0.4702 & 6{,}876{,}587 & Optional training, semi-supervised learning, noisy-label robustness studies, and qualitative analysis. Estimated precision and recall are at least 75\%, but known issues are documented. \\
Tier~3: major rework required & 36 & 0.7052 & not released & Labels are not released because substantial annotation defects were identified. QC metadata is retained for provenance. \\
Tier~4: essentially unannotated & 7 & 0.1371 & not released & Labels are not released because the tile was essentially unannotated or otherwise unusable as labeled data. QC metadata may be retained for provenance. \\
\bottomrule
\end{tabularx}
\end{table}

The QC metadata table includes the tile identifier, QC tier, release status, recommended use, the original free-text QC note, structured issue fields, and the optional \texttt{noted\_ok\_classes} field. The structured issue fields record whether the QC note mentioned selection-geometry issues, continuity issues, missed detections, misclassification issues, or noise. When possible, these fields identify the affected parent or child class names; otherwise, they indicate that the issue was noted generically. The \texttt{noted\_ok\_classes} field is used only when QC notes explicitly identified classes as acceptable despite other tile-level issues. It is intentionally non-exhaustive and is not populated for Tier~1 tiles, because Tier~1 status already indicates that the tile is suitable for curated evaluation subject to the documented tier threshold.

\begin{figure}
    \centering
    \includegraphics[width=\textwidth]{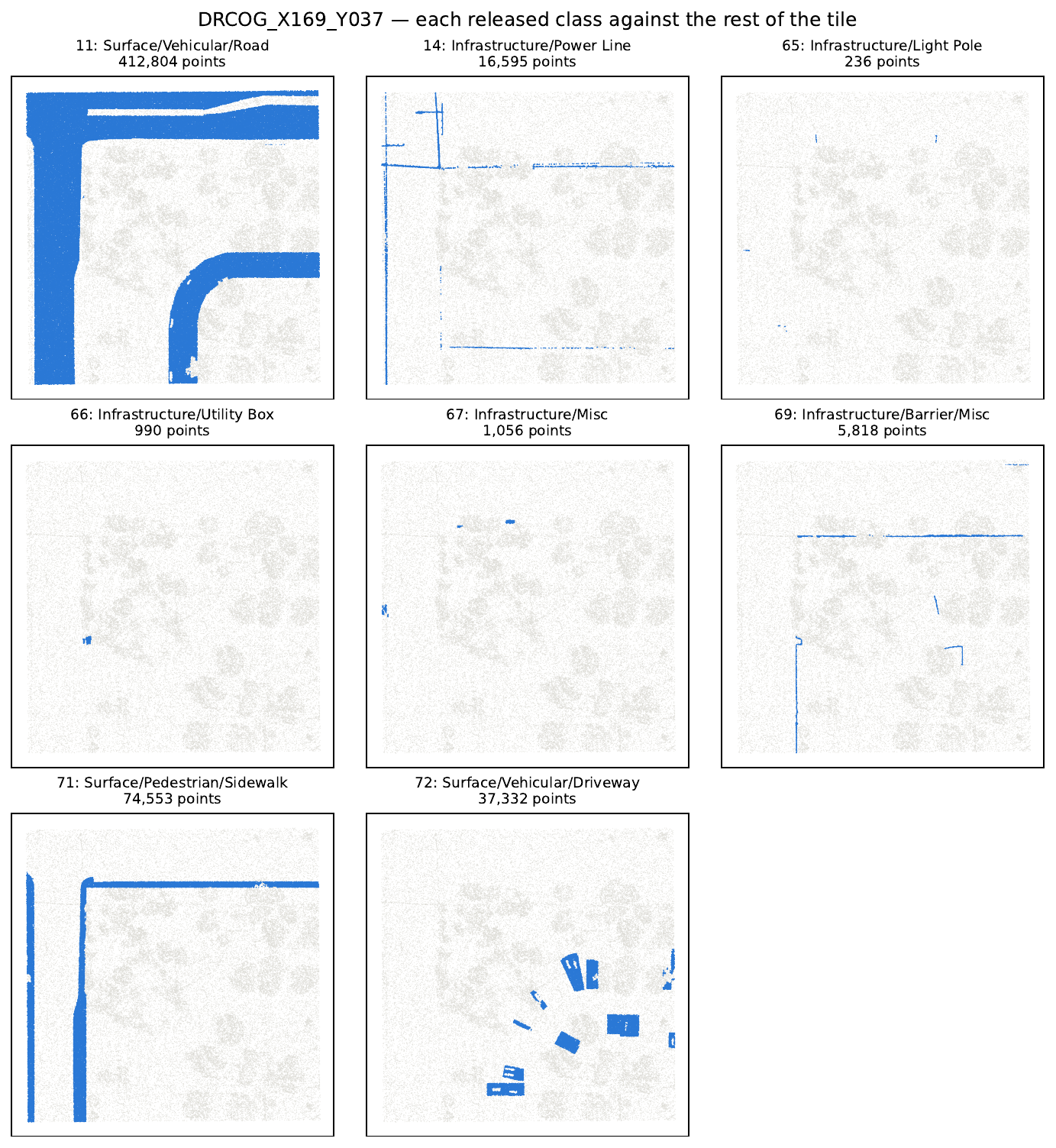}
    \caption{Released manual semantic labels for a single Tier~1 tile (\texttt{DRCOG\_X169\_Y037}), shown in plan view with one panel per class present in the tile. Labeled points are drawn in blue against the remainder of the tile in gray. Rendering one class per panel makes the characteristic geometry of each class visible: continuous linear extents for roads and sidewalks, sparse point clusters for utility boxes and light poles, and elevated linear features for power lines.}
    \label{fig:manual_label_planview}
\end{figure}

\begin{figure}[htbp]
    \centering
    \includegraphics[width=\linewidth]{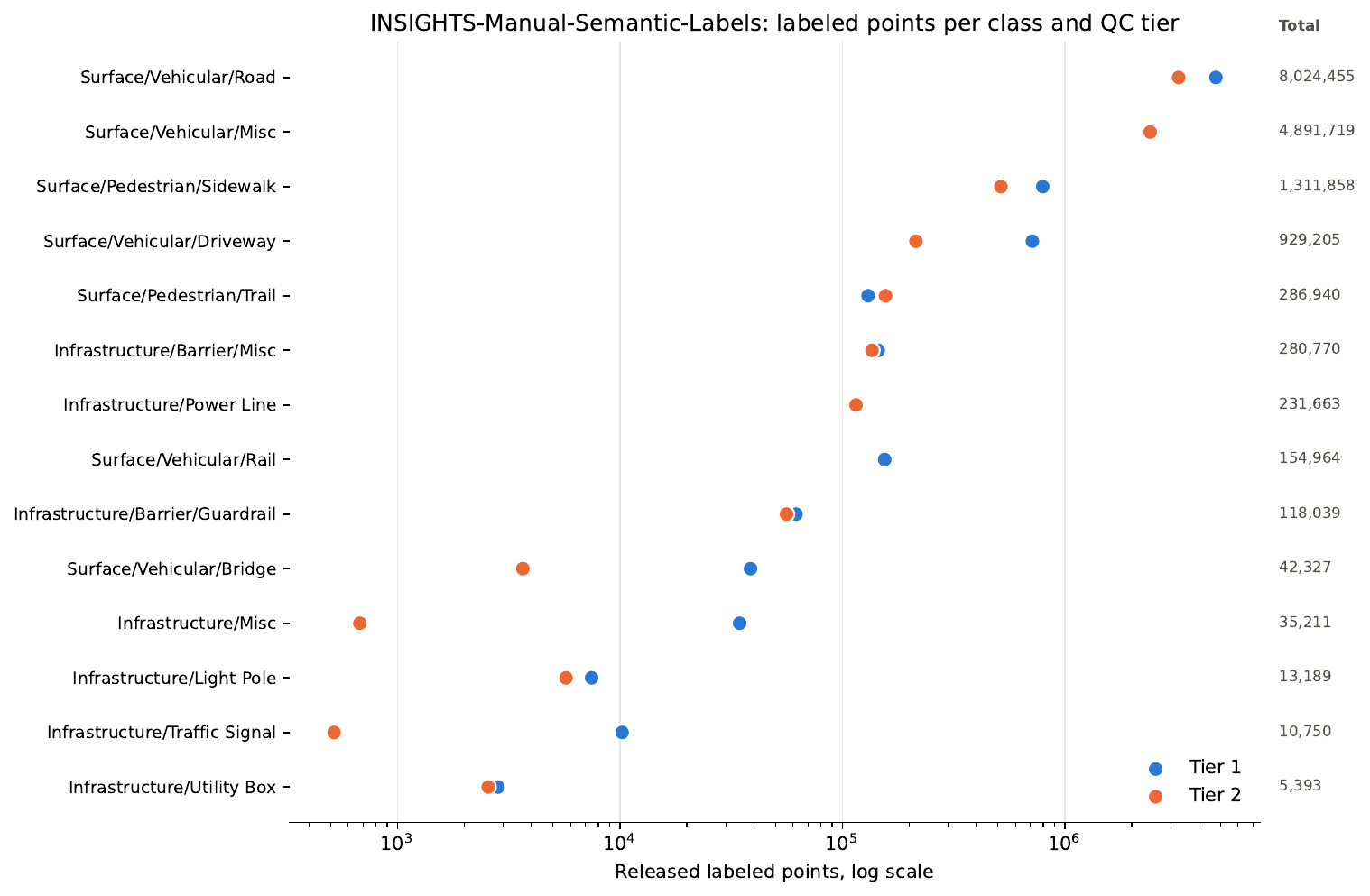}
    \caption{Released labeled points per class and QC tier, on a logarithmic scale; totals are given at the right. The distribution spans more than three orders of magnitude, which follows from the differing physical extent of each class: a single road surface contributes millions of points while a utility box contributes a few thousand. Tier~0 is omitted because its tiles contain no labeled points by construction.}
    \label{fig:manual_label_class_counts}
\end{figure}

Table~\ref{tab:class_points} and Figure~\ref{fig:manual_label_class_counts} summarize the number of released labeled points per class and QC tier. Because the release is QC-stratified, class counts should be interpreted by QC tier rather than by a conventional train/validation/test split. Figure~\ref{fig:manual_label_planview} shows the released labels for one Tier~1 tile, one class per panel, and Figure~\ref{fig:manual_label_tiles} shows where the released tiles fall within the two metropolitan regions.

\begin{table}[htbp]
\caption{Number of released annotated points per class, by QC tier. Tier~0 tiles are negative controls and contain no labeled points by construction. Tier~3 and Tier~4 labels are excluded because they are not released. Counts are published per tile in the label GeoParquet index, from which this table is generated.}
\label{tab:class_points}
\small
\centering
\begin{tabularx}{\linewidth}{@{}X r r r r@{}}
\toprule
\textbf{Class name} & \textbf{Tier~0} & \textbf{Tier~1} & \textbf{Tier~2} & \textbf{Total released} \\
\midrule
\texttt{Infrastructure/Traffic Signal} & 0 & 10{,}231 & 519 & 10{,}750 \\
\texttt{Infrastructure/Power Line} & 0 & 116{,}489 & 115{,}174 & 231{,}663 \\
\texttt{Infrastructure/Light Pole} & 0 & 7{,}463 & 5{,}726 & 13{,}189 \\
\texttt{Infrastructure/Utility Box} & 0 & 2{,}833 & 2{,}560 & 5{,}393 \\
\texttt{Infrastructure/Misc} & 0 & 34{,}533 & 678 & 35{,}211 \\
\texttt{Infrastructure/Barrier/Guardrail} & 0 & 61{,}937 & 56{,}102 & 118{,}039 \\
\texttt{Infrastructure/Barrier/Misc} & 0 & 144{,}939 & 135{,}831 & 280{,}770 \\
\texttt{Surface/Pedestrian/Trail} & 0 & 130{,}514 & 156{,}426 & 286{,}940 \\
\texttt{Surface/Pedestrian/Sidewalk} & 0 & 795{,}727 & 516{,}131 & 1{,}311{,}858 \\
\texttt{Surface/Vehicular/Driveway} & 0 & 714{,}958 & 214{,}247 & 929{,}205 \\
\texttt{Surface/Vehicular/Bridge} & 0 & 38{,}666 & 3{,}661 & 42{,}327 \\
\texttt{Surface/Vehicular/Rail} & 0 & 154{,}964 & 0 & 154{,}964 \\
\texttt{Surface/Vehicular/Road} & 0 & 4{,}775{,}302 & 3{,}249{,}153 & 8{,}024{,}455 \\
\texttt{Surface/Vehicular/Misc} & 0 & 2{,}471{,}340 & 2{,}420{,}379 & 4{,}891{,}719 \\
\midrule
\textbf{All classes} & \textbf{0} & \textbf{9{,}459{,}896} & \textbf{6{,}876{,}587} & \textbf{16{,}336{,}483} \\
\bottomrule
\end{tabularx}
\end{table}

\section*{Technical Validation}

\subsection*{LiDAR georegistration validation}
\label{sub:lidar-validation}

We evaluated absolute georegistration using the GCPs withheld from the registration adjustment. For each held-out GCP we compared the LiDAR location with the surveyed GPS location, after the RANSAC-estimated rigid transformation was applied. Residuals were computed independently along each axis. The root mean square errors are \SI{1.21}{\meter} in X, \SI{1.21}{\meter} in Y and \SI{0.36}{\meter} in Z, a combined horizontal radial RMSE of \SI{1.71}{\meter}. These residuals include the survey uncertainty of the control points as well as any remaining registration error. They therefore describe end-to-end agreement with the control survey, not sensor precision alone.

The surveyed coordinates of the control points are not available for release. These residuals should therefore be read as a record of the registration achieved at the control points at processing time. They are not a verifiable specification of the accuracy of the released product. Two properties of the adjustment limit them further. A single rigid transformation was applied to the whole release. RANSAC fits a consensus subset, and is by design insensitive to correspondences that disagree with it. The reported RMSE therefore does not capture variation between sorties, and such variation exists, as reported below. As such, we do not guarantee the absolute geopositioning of \texttt{INSIGHTS-LiDAR}. Users for whom absolute accuracy is essential should establish it over their own area of interest.

Local geometry, as characterized by the ASPRS Positional Accuracy Standards ``within-swath smooth surface precision''~\cite{ASPRS_PosAcc_Ed2}, is precise to \SI{21}{\milli\meter} in elevation. This quantity governs the precision of measurements made within a tile. It describes the dispersion of returns on a single surface, not the tie of the point cloud to a terrestrial reference frame. We measured it as that standard prescribes, by fitting planes to small patches of hard, flat ground and roof and taking the robust dispersion of returns about each plane. Patches were selected on cell-averaged surface estimates rather than on point-level dispersion, so the selection is independent of the quantity measured. Real surface texture was bounded separately, by differencing random halves of each patch. The measurement covers 1.08 million one-metre patches in 1{,}441 tiles across all seventeen sorties. The dispersion is \SI{21}{\milli\meter} as a normalized median absolute deviation, and per-sortie values span \SIrange{20.7}{21.8}{\milli\meter}. The return-to-return component is \SI{20.2}{\milli\meter}, which leaves about \SI{6}{\milli\meter} attributable to texture. The slope dependence of the residual implies a horizontal component of order \SI{5}{\centi\meter}.

That precision applies to short baselines and does not describe a whole tile. A measurement spanning tens of metres therefore carries a larger error than the single-return figure implies. Two independent components govern it. The first is the departure of a real planar surface from a single plane, which we measured as a structure function of plane residuals against separation. The second is the systematic tilt between two sorties observing the same ground, obtained by fitting a plane to the difference between their surfaces. Reporting correlated elevation error against lag distance, rather than as one value, follows established practice for elevation products~\cite{Hugonnet2022}. It is necessary here because returns a few metres apart share a trajectory solution and overlapping passes.

Departure from planarity grows as approximately \(10.5\,h^{0.41}\)~\si{\milli\meter} for baseline \(h\) in metres. That gives \SI{27}{\milli\meter} at \SI{10}{\meter} and \SI{79}{\milli\meter} at \SI{140}{\meter}. The inter-sortie tilt is \SI{0.7}{\milli\meter\per\meter} at the median and \SI{13}{\milli\meter\per\meter} at maximum. It grows linearly with baseline and adds in quadrature. At the median tilt the two components are equal near \SI{30}{\meter}, and the tilt dominates beyond \SI{100}{\meter}. The same relation accounts for the \SI{3}{\centi\meter} shape agreement between overlapping sorties. A uniform gradient \(g\) across a tile of side \(L\) has spatial standard deviation \(gL/\sqrt{12}\). That figure is therefore the tilt expressed as a spread, and not a measure of dispersion.

At feature scale the absolute figures govern instead. A horizontal offset of order \SI{1}{\meter} is comparable to the width of a curb, a lane edge or a sidewalk. A direct overlay of an external vector layer may therefore be displaced by more than the feature being matched. The DRCOG planimetric layers required a \SI{4.667}{\foot} shift before agreeing with the LiDAR geometry, which is consistent with that scale.

\subsection*{Independent georegistration assessment against an external elevation product}
\label{sub:independent-georegistration}

Because the control survey is not part of the release, we provide an additional source of georegistration characterization using only public data. \texttt{INSIGHTS-LiDAR} was compared against the USGS 3DEP \SI{1}{\meter} bare-earth digital elevation model~\cite{USGS_3DEP_Lukas2016,USGS_3DEP_Standards,USGS_3DEP_1m}, which shares the released tiles' vertical datum. That model is not one continuous surface. It is assembled from discrete lidar acquisition projects, each covering a defined area at a defined time, and USGS documents it as seamless within a project but not necessarily seamless between projects~\cite{USGS_3DEP_1m}. Thirteen such projects, spanning collection years 2013 to 2023, cover the INSIGHTS footprint. Reference coverage was drawn from all of them, and each tile was compared against the most recent project covering it.

Vertical and horizontal error require opposite terrain, so they were measured separately. On flat ground a horizontal misregistration produces almost no vertical difference, which isolates the vertical component. Horizontal error is recoverable only where there is slope, because a horizontal displacement appears in elevation in proportion to the terrain gradient. The vertical comparison therefore uses flat bare ground, over up to 30 interior tiles per sortie. The horizontal co-registration uses sloped bare ground, over up to 40 tiles per sortie, in the derivative form of the method of Nuth and K\"a\"ab~\cite{NuthKaab2011}. Both restrict cells to bare earth by a morphological opening of the per-cell ground estimate, which removes objects standing above their surroundings while preserving terrain and uses no information from the reference. Table~\ref{tab:external-georeg} reports both. The scripts that produce these results are released with the dataset as \texttt{compare\_3dep.py}, \texttt{ramp\_fit.py} and \texttt{coregister\_3dep.py}. Supplementary Note~1 gives the estimators and their validation in full.

\begin{table}[htbp]
\centering
\caption{Georegistration against the USGS 3DEP \SI{1}{\meter} bare-earth DEM, per sortie. \textbf{Vertical} columns come from flat bare ground, sampling up to 30 interior tiles per sortie: \emph{tiles} is the number yielding a usable difference, \emph{diff.} the median difference (INSIGHTS minus reference), \emph{spread} the standard deviation of that difference across the sortie's tiles, and \emph{pattern} whether the variation across the sortie is a ramp along the flight direction, an effectively constant bias, or a gradient that is significant but not confirmed (see text). \emph{Grad.} is the fitted along-corridor gradient, given only where the ramp is confirmed. \textbf{Horizontal} columns come from sloped bare ground, sampling up to 40 tiles per sortie, and give the translation that must be applied to \texttt{INSIGHTS-LiDAR} to bring it onto the reference. A dash means no displacement could be resolved: for \texttt{DRCOG} and \texttt{I25N} because the terrain carries too little gradient, and for \texttt{I80East} because its displacement varies along the sortie. In neither case is it a statement that the registration is good. \emph{Ref.} is the epoch of the 3DEP project or projects used; the gap to the June 2025 collection admits real change into the difference.}
\label{tab:external-georeg}
\small
\setlength{\tabcolsep}{4pt}
\begin{tabular}{@{}l rrr l r rrrr l@{}}
\toprule
& \multicolumn{5}{c}{\textbf{Vertical}} & \multicolumn{4}{c}{\textbf{Horizontal}} & \\
\cmidrule(lr){2-6}\cmidrule(lr){7-10}
\textbf{Sortie} & tiles & \makecell{diff.\\ (m)} & \makecell{spread\\ (m)} & pattern & \makecell{grad.\\ (mm/m)} & tiles & \(\Delta x\) (m) & \(\Delta y\) (m) & \makecell{shift\\ (m)} & \textbf{Ref.} \\
\midrule
\texttt{DRCOG} & 30 & -0.60 & 0.61 & constant & --- & 40 & --- & --- & --- & 2020 \\
\texttt{FrontRange} & 30 & -0.98 & 0.37 & constant & --- & 40 & +1.05 & -0.73 & 1.28 & 2020 \\
\texttt{I15South} & 27 & -1.82 & 2.19 & ramp & -0.09 & 27 & +1.46 & -0.14 & 1.47 & 2013/2014/2023 \\
\texttt{I25N} & 30 & -0.65 & 1.81 & unconf. & --- & 36 & --- & --- & --- & 2013/2020/2021 \\
\texttt{I25S2} & 29 & -0.56 & 0.78 & ramp & +0.12 & 40 & +1.18 & -0.21 & 1.20 & 2020 \\
\texttt{I70A} & 30 & -0.93 & 0.29 & constant & --- & 40 & +1.21 & -0.78 & 1.43 & 2020/2023 \\
\texttt{I70BC} & 30 & -0.68 & 2.72 & ramp & -0.16 & 40 & +1.21 & -0.62 & 1.36 & 2016/2020 \\
\texttt{I70D} & 30 & -0.47 & 1.02 & ramp & +0.19 & 40 & +1.61 & -0.22 & 1.62 & 2016 \\
\texttt{I70E} & 30 & -0.90 & 0.37 & unconf. & --- & 40 & +1.49 & -0.82 & 1.70 & 2016 \\
\texttt{I70F} & 29 & -1.06 & 1.45 & ramp & +0.27 & 40 & +1.82 & -0.53 & 1.89 & 2016 \\
\texttt{I70G} & 30 & +0.20 & 2.07 & ramp & +0.24 & 40 & +1.93 & -0.77 & 2.08 & 2016 \\
\texttt{I70H} & 24 & -0.54 & 1.55 & ramp & -0.20 & 39 & +1.95 & -0.48 & 2.01 & 2016 \\
\texttt{I70I} & 30 & -0.68 & 1.09 & ramp & -0.19 & 40 & +1.95 & -0.15 & 1.96 & 2016 \\
\texttt{I80East} & 26 & -0.90 & 2.80 & unconf. & --- & 35 & --- & --- & --- & 2016/2018/2020/2023 \\
\texttt{I80P1} & 25 & -1.09 & 3.79 & unconf. & --- & 37 & +1.99 & -0.23 & 2.00 & 2020/2023 \\
\texttt{I80P2} & 28 & -1.58 & 0.49 & constant & --- & 23 & +1.05 & -0.87 & 1.36 & 2023 \\
\texttt{SLC} & 24 & -0.61 & 0.27 & unconf. & --- & 22 & +1.37 & -0.45 & 1.45 & 2023 \\
\bottomrule
\end{tabular}
\end{table}

\subsubsection*{Vertical agreement}

We highlight two findings relevant for downstream use. The released elevations sit below the reference almost everywhere, so terrain read directly from the tiles is lower than the reference places it. More consequentially, the difference is not constant within a sortie: in most sorties it drifts steadily along the flight direction. A drift of a fraction of a millimetre per metre is imperceptible locally. Over a corridor tens of kilometres long, however, it accumulates to metres. No single vertical offset therefore describes a sortie, and a correction estimated at one end of a corridor will be wrong at the other. Table~\ref{tab:external-georeg} gives the difference, its spread and the pattern for each sortie. The difference is negative in sixteen of the seventeen, with a median across sorties of \SI{-0.68}{\meter}.

The difference was measured against the 3DEP model over flat, bare ground. Restricting to flat ground isolates the vertical component. Bare earth is isolated by a morphological opening of the per-cell ground estimate. That opening removes buildings and vegetation, and uses no information from the reference. Within-tile precision is a few centimetres, so the per-tile differences are well resolved. The drift was then characterized by fitting those differences against position along each sortie's principal axis. Significance was assessed by permutation and by leave-one-out prediction rather than by the coefficient of determination, which is unreliable at these sample sizes. A long corridor crosses more than one acquisition project, and six of the seventeen sorties do so, one of them crossing four. Where the reference steps at a boundary between projects flown years apart, and that boundary falls near one end of a corridor, the step imitates a drift. Each fit was therefore repeated using only the tiles from the single project that contributed the most. A gradient that does not survive that test is reported as unconfirmed rather than as a drift. Of 510 tiles sampled, 28 were excluded for yielding too few bare-earth cells or an unusable within-cell scatter.

The drift also accounts for the vertical disagreement between overlapping sorties, which was measured separately by differencing the two sorties' own surfaces. Each fitted drift gives a predicted difference from the reference at any point along its sortie. Where two sorties overlap, subtracting one prediction from the other gives the vertical offset expected between them at that place. This prediction uses nothing from the overlap measurements themselves. Set against the offsets measured directly there, it leaves a root-mean-square residual of \SI{0.89}{\meter}. Replacing each drift with a single constant bias per sortie raises the residual to \SI{4.36}{\meter}, which is within a few per cent of the \SI{4.49}{\meter} left by applying no correction at all. A constant offset per sortie is therefore not a weaker correction than the drift model but an ineffective one. The metre-scale disagreements between sorties are the same drift observed a second way.

The remaining residual sets what such a correction can achieve. At \SI{0.89}{\meter} it is five times smaller than the disagreement it removes. Applying a constant and a gradient per sortie therefore turns a metre-scale step at a sortie boundary into a sub-metre one. It is also some thirty times the precision with which the overlaps themselves are measured. What remains is therefore unmodelled structure rather than measurement noise. A straight line does not capture curvature along a corridor, and the across-corridor component is not measured at all. Such a correction reduces the disagreement rather than removing it, and does not make two sorties consistent to the centimetric precision with which each observes its own ground. Six sorties overlap no other sortie, so this check does not extend to them.

We identify two caveats with this method. The ground estimator sits below the cell median, by \SI{0.06}{\meter} typically and by up to \SI{0.43}{\meter} in the sorties whose returns scatter most. The tabulated differences are therefore lower bounds by that amount. And the cause is not established: per-flight-line adjustment and differing treatment of the vertical datum are both consistent with what is observed.

One implication qualifies the control-point residuals. Where two sorties observing the same ground disagree vertically by \(\Delta\), at least one departs from the true surface by at least \(\Delta/2\) there. The largest disagreement measured therefore implies an absolute vertical error somewhere in the release of at least \SI{4.5}{\meter}. That is not contradictory with the control-point figures, but it is not interchangeable with them: those describe an average agreement near the control points, whereas this comparison samples where sorties meet.

\subsubsection*{Horizontal agreement, and its direction}

The release is displaced horizontally in a consistent direction rather than scattered about the reference. Both components hold the same sign in every sortie that can be measured, so the tiles sit west and north of where the reference places them. This has one favorable consequence and one hazard. A displacement with a consistent direction can be removed by a single local translation, which a random error of the same size could not. But an unadjusted overlay of an external layer displaces features consistently rather than symmetrically, so the error does not average out across a study area. Table~\ref{tab:external-georeg} gives the displacement per sortie. The correction that brings the tiles onto the reference points east-southeast, on a bearing of \ang{107}, with a median magnitude of \SI{1.55}{\meter}.

Displacement was measured by co-registering each sortie against the 3DEP model over sloped bare ground. A horizontal displacement between two surfaces appears in elevation in proportion to the terrain gradient. Regressing the elevation difference on the components of that gradient therefore returns the displacement, following the methodology of ~\cite{NuthKaab2011}. Two further terms are carried in the fit. One vertical offset per tile absorbs the vertical drift described above. A term in gradient magnitude absorbs the ground estimator, which sits toward the downhill edge of a sloped cell. Slope by itself is not sufficient. What identifies a displacement is variation in slope and aspect, because on a uniform hillside a vertical offset and a horizontal displacement cannot be told apart. Estimates are therefore pooled across each sortie's tiles, and the reported uncertainty reflects the scatter between them. The estimator was checked against known truth twice: by translating the point clouds by a known amount, and by substituting the reference surface for the point elevations so that the true displacement is zero. \texttt{coregister\_3dep.py} performs both tests, and Supplementary Note~1 reports them.

The direction is better determined than the magnitude, because the reference limits the magnitude. The per-tile estimates were grouped by the acquisition project each was compared against. Between projects the mean easting displacement varies with a standard deviation of \SI{0.44}{\meter}, more than twice the scatter within a project. Projects flown from 2020 onward give a smaller displacement than the earlier ones. The bearing is stable across those vintages. We therefore attach a systematic uncertainty of order \SI{0.4}{\meter} to the magnitude. Differences of a few tenths of a metre between sorties whose references differ should not be read as properties of the release. The easting displacement rises steadily along the I-70 corridor, for instance. That resembles a geographic gradient, but it coincides with a change of reference project along the same corridor.

The magnitude, direction and accompanying vertical component together identify a candidate cause. It is one that would be correctable in processing rather than a limit of the instrument. NAD83(2011) is fixed to the North American plate, whereas satellite positioning is computed in a global reference frame such as ITRF or WGS84. The two differ across the conterminous United States by of order a metre and a half, in a direction that depends on position and epoch. At the June 2025 collection epoch that difference is about \SI{1.45}{\meter} on a bearing near \ang{108} for both metropolitan areas. It matches the measurement in all three components. This is the pattern a trajectory or control solution would produce if it were computed in a global frame and then treated as NAD83(2011). Two observations narrow the field further. The displacement is fixed in the ground frame rather than the aircraft frame, since north--south and east--west corridors show the same absolute direction; that excludes boresight, heading and timing-lag errors. And the frame difference rotates with epoch, so the measured bearing agrees with the collection date rather than with a legacy realization.

We do not assert that cause. The prediction unique to a frame error is a geographic gradient. Between the two metropolitan areas it amounts to about \SI{0.1}{\meter}, well below the reference-related uncertainty above. A constant instrumental or control-coordinate offset of the same size and direction fits the observations equally well. Separating the two would require control of known frame and epoch.

Three sorties cannot be measured this way, for two different reasons. \texttt{DRCOG} and \texttt{I25N} are flat. Their terrain gradients are roughly a fifth of those where the method succeeds, so the terrain does not carry the information and additional tiles do not help. A small displacement returned with a large standard error is evidence of insufficient leverage, not of good registration. \texttt{I80East} fails for the opposite reason. Its terrain is workable, but its per-tile estimates scatter more than twice as widely as elsewhere, so no single displacement describes the sortie. The vertical comparison finds the same sortie neither constant nor drifting. Together these indicate that horizontal displacement varies within a sortie as well as between sorties.

For \texttt{DRCOG}, the one metropolitan core among the three, an independent indication comes from the label production described in Methods. Aligning the DRCOG planimetric polygons to the LiDAR required shifting them \SI{4.667}{\foot} west. Because the polygons moved west to meet the LiDAR, the point cloud lies west of the planimetric layer. That is the same direction, and a comparable distance, as the co-registration finds elsewhere in the release. We claim no closer agreement. The two use different references and different principles, \texttt{DRCOG}'s own estimate is unresolved, and the polygon alignment found essentially no northing offset where the co-registration finds one.

\subsubsection*{Limitations}

We highlight the following limitations of this approach. The reference carries its own error, of order \SI{10}{\centi\meter} vertically and of order a metre horizontally, and is the dominant term in the magnitude uncertainty above. The reference epochs vary between projects and all precede the June 2025 collection, so real change contributes to the difference; the reference year is reported per sortie in Table~\ref{tab:external-georeg}. Reference coverage is incomplete, and 9\% of the tiles drawn for the horizontal comparison had no 3DEP \SI{1}{\meter} tile covering them, which is why the tile counts vary. The vertical comparison is restricted to flat ground and the horizontal to sloped ground, so neither speaks to the other. The horizontal estimate also resolves only the along-corridor component in sorties whose sampled tiles are nearly collinear. Finally, both comparisons sample tens of tiles from sorties containing thousands, so they characterize a sortie rather than certify any individual tile.

\subsection*{Agreement between the GIS-derived and manual surface labels}

The GIS-derived product is fit for wide, well-mapped surfaces and not for narrow ones. It agrees closely with hand annotation on road, and much less well on sidewalk. Driveway cannot be assessed on this sample at all. The cause is spatial displacement rather than a difference in what each product detects, and displacement costs a narrow feature proportionally more than a wide one.

The two products label the same points by independent means. \texttt{INSIGHTS-GIS-Surface-Labels} uses a point-in-polygon test against the DRCOG planimetric layers. \texttt{INSIGHTS-Manual-Semantic-Labels} uses human annotation of the point cloud. Nine Tier~1 tiles are co-located with a GIS-surface tile, and three classes are defined by both products. For each tile the manual labels were mapped back into projected coordinates using the per-tile parameters in the label index, then matched to the GIS-labelled points by nearest neighbor. All points matched, which confirms that the two products describe the same point set and that the normalization inverts as documented. Table~\ref{tab:label-agreement} reports precision, recall and intersection over union, with the Tier~1 labels as the reference.

\begin{table}[htbp]
\centering
\caption{Agreement between \texttt{INSIGHTS-GIS-Surface-Labels} and the Tier~1 manual semantic labels, over the 14{,}480{,}864 points of the nine co-located tiles. Precision and recall are computed with the manual labels as reference; both products carry their own error, so these figures measure agreement rather than the accuracy of either product, and disagreement is not attributable to the GIS product by default. The driveway row is reported for completeness only: the DRCOG driveway layer is commissioned per municipality, and only two of the nine tiles contain any driveway polygon, so these values characterize source-layer coverage rather than labeling agreement.}
\label{tab:label-agreement}
\small
\begin{tabular}{@{}l r r r r r r@{}}
\toprule
\textbf{Class} & \textbf{Manual pts} & \textbf{GIS pts} & \textbf{Both} & \textbf{Precision} & \textbf{Recall} & \textbf{IoU} \\
\midrule
Road     & 1{,}699{,}910 & 1{,}702{,}405 & 1{,}444{,}987 & 84.9\% & 85.0\% & 73.8\% \\
Sidewalk &   350{,}283 &   330{,}359 &   153{,}257 & 46.4\% & 43.8\% & 29.1\% \\
Driveway &   244{,}942 &    89{,}188 &    14{,}268 & 16.0\% &  5.8\% &  4.5\% \\
\bottomrule
\end{tabular}
\end{table}

These figures describe agreement, not the accuracy of either product. The Tier~1 labels are the higher-provenance source, but they are not ground truth. Annotators had contextual imagery available, as described in Methods, but that context sat outside the point cloud view. Recognising that a sidewalk runs along a street is easier than placing its edges precisely among the returns. The resulting error is a boundary error, which is exactly what an intersection-over-union statistic penalises. The QC reviewer who assigned the tier worked from the same evidence under the same constraint. A reviewer is therefore no better placed than the annotator to catch a systematic alignment error. Some part of the disagreement reported here belongs to the manual product.

The marginal totals indicate why agreement degrades with feature width. For road and sidewalk the two products find almost the same quantity of surface, but they disagree on which points it comprises. That pattern indicates displacement rather than detection failure. A displacement of about a metre removes a modest fraction of a roadway twelve metres wide, and a large fraction of a sidewalk one or two metres wide. Per-tile agreement also varies considerably around the pooled figures, which indicates that no single mechanism explains all of the disagreement.

Driveway cannot be assessed on this sample, for two reasons external to either product. The first is coverage. The DRCOG driveway layer is not a uniform regional product, because individual municipalities elected whether to commission it. It is therefore absent by construction over parts of the region, and only two of the nine co-located tiles contain any driveway polygon. The second reason is definitional. The two products use different senses of the class: the manual taxonomy includes commercial and structured-parking access, whereas the DRCOG layer carries a narrower, principally residential sense. Restricting the comparison to the two tiles with source coverage raises agreement only marginally, and those tiles disagree in opposite directions. We therefore report the driveway figures as inconclusive on this sample.

These results support the intended use of the GIS-derived product. For wide, well-mapped surfaces it agrees closely enough with hand annotation to serve as weak supervision over a far larger area than the manual product covers. For narrow surfaces it should be treated as an approximate spatial prior. For driveways, coverage must be established before the layer is used at all, because an unlabeled ground point carries no evidence that a driveway is absent.

\subsection*{Manual annotation label quality}

The quality-control review assigned each candidate tile to a tier. Methods gives the procedure, the tier definitions and the failure-mode vocabulary under \emph{Annotation quality-control review}; here we report the outcome. The review covered 106 candidate tiles. Table~\ref{tab:manual-qc-tiers} gives the count, area and labelled-point count of each tier. The 55 Tier~1 and Tier~2 tiles are released as label files. The Tier~0 tiles are documented as confirmed empty and carry no labelled points. Tier~3 and Tier~4 labels are withheld.

Two properties of the review bound how its results should be used. First, the residual error in released labels is not distributed uniformly. The failure modes identified are those typical of cuboid-based annotation of dense airborne LiDAR, so error concentrates at feature boundaries and along features that should be continuous. Second, the structured issue indicators in the metadata are not exhaustive per-class audits. They record what a reviewer observed while assigning a tier. A blank field therefore means an issue was not noted, not that it is absent. Users who filter on those fields should treat them as evidence of known problems rather than as a certificate of their absence.

\subsection*{Point density and coverage consistency}

Sparse tiles in this release are not acquisition failures. Almost all of them lie at the edge of a collection or over open water. Both causes are expected, and both are artifacts of how density is defined rather than evidence of missing data. This distinction matters when tiles are filtered by density, because a user who discards every sparse tile removes edge coverage that is otherwise sound.

Density here is the point count from the tile metadata divided by the area of the nominal tile footprint. The footprint describes the tiling cell, not the area the returns occupy. A tile at the edge of a collection is therefore only partly filled, but still contributes its full nominal area to the denominator. Water behaves differently: the tile is collected normally, but the surface absorbs the transmitted pulse and returns few detections.

We tested both explanations on the low-density tail. The extreme end of that tail is bounded by point count rather than density, so it can be described without any area convention. Of the 82{,}429 released tiles, 379 hold fewer than 1{,}000 points and 67 hold fewer than 10. Each tile was then classified by its position in its sortie's tiling grid. A tile is \emph{interior} if all eight grid neighbors are present in the same sortie, and \emph{non-interior} otherwise. Non-interior tiles make up 16.4\% of the release. We repeated the classification geometrically, by buffering each footprint and counting intersecting footprints in the same sortie, and the two assignments agree for every tile.

The boundary effect accounts for most of the tail. Of the tiles holding fewer than 1{,}000 points, 96.6\% are non-interior, against a base rate of 16.4\%. Conditioning on density gives the same answer: 97.0\% of tiles below \SI{10}{\points\per\square\meter} are non-interior. The relation is equally clear in the other direction. Interior tiles have a median density of \SI{83.0}{\points\per\square\meter}, and non-interior tiles a median of \SI{32.2}{\points\per\square\meter}.

Water accounts for most of the remainder. Across the release, 1.5\% of tiles are more than half open water, from an intersection of the tile footprints with the NLCD 2021 land-cover product~\cite{USGS_NLCD_2021}. Among the sparse tiles the boundary test does \emph{not} explain, that figure rises to 76.1\%. Together the two effects account for 99.5\% of the tiles below \SI{10}{\points\per\square\meter}. Eighteen tiles, half a per cent of that stratum, are explained by neither. These are the only candidates for an acquisition or processing anomaly in the release.

\subsection*{Point cloud noise characterization}
\label{sub:noise-characterization}

Residual noise is present in the released point clouds, and it is not uniform across the release. Some sorties are effectively clean. One is unusable for geometric work. The rest fall between. No noise classification is distributed with the data: \texttt{Classification} is zero for every point, as stated in Data Records. Users who need clean geometry must therefore detect the noise themselves, and the effort required differs by sortie.

Three patterns occur. We use the ASPRS vocabulary for two of them as description~\cite{asprs_las14_r15}: \emph{high noise} for spurious returns above the terrain surface, and \emph{low noise} for spurious returns below it. Both are sparse and free-floating. The third pattern is a spatially extensive layer of returns that lies well above the terrain in a narrow height band. We describe this layer geometrically and do not attribute it to a sensor or processing mechanism, which the released data alone cannot establish.

Noise was measured on a seeded random sample of 30 interior tiles from each sortie, 510 tiles in total. A coarse terrain reference was subtracted first, so that every point carries a height above ground. Returns more than \SI{20}{\meter} above ground count as high noise, and more than \SI{2}{\meter} below ground as low noise. The tabulated rates also require three-dimensional isolation, because real structures are tall and would otherwise be counted. The banded layers are too dense to satisfy an isolation test, so they are identified instead by their areal density in plan view, which is far below that of a real surface. The criteria were checked against a downtown-highrise negative control and are insensitive to the terrain percentile used (Supplementary Note~2).

Table~\ref{tab:noise-by-sortie} reports the result in parts per million. Read the high-noise column as a lower bound, not as a sortie's total contamination. It counts only returns that meet both the height and the isolation criterion, so it excludes the banded layers almost entirely. In \texttt{I70E} the tabulated rate is 0.27\% of returns, whereas 9--16\% of that sortie's returns lie above \SI{20}{\meter} above ground.

\begin{table}[htbp]
\centering
\caption{Noise by sortie, from 30 interior tiles sampled per sortie. \textbf{High} and \textbf{low noise} rates are parts per million of the points in a tile, as the median and 90th percentile across sampled tiles, and count only returns meeting both the height and the isolation criterion. \textbf{Tiles} gives the percentage of sampled tiles whose rate exceeds 10 parts per million, so a sortie may show a nonzero 90th percentile while this column reads 0 if no tile passes that threshold. The \textbf{artifact layer} columns are computed over affected tiles only and describe all returns above \SI{20}{\meter} above ground, without the isolation criterion, because a banded layer is too dense to satisfy it: \emph{extent} is the share of occupied \SI{5}{\meter} cells covered, \emph{dens.} the areal density of those returns in \si{\points\per\square\meter}, and \emph{ratio} that density divided by the tile's own sampling density. \textbf{Band} is the median height above ground of the isolated returns above \SI{20}{\meter}, with interquartile range in parentheses; a dash means too few such returns to characterize. Because the artifact-layer and band columns describe different populations, their point counts are not comparable.}
\label{tab:noise-by-sortie}
\small
\setlength{\tabcolsep}{4pt}
\begin{tabular}{@{}l rr rr rr rrr r@{}}
\toprule
& \multicolumn{2}{c}{\textbf{High noise (ppm)}} & \multicolumn{2}{c}{\textbf{Low noise (ppm)}} & \multicolumn{2}{c}{\textbf{Tiles (\%)}} & \multicolumn{3}{c}{\textbf{Artifact layer}} & \\
\cmidrule(lr){2-3}\cmidrule(lr){4-5}\cmidrule(lr){6-7}\cmidrule(lr){8-10}
\textbf{Sortie} & med. & p90 & med. & p90 & high & low & extent & dens. & ratio & \textbf{Band (m)} \\
\midrule
\texttt{DRCOG}      &    0.0 &    0 &   0.0 &    10 & 3   & 13  & 5.8\%  & 1.8  & 0.039 & 41 (16) \\
\texttt{FrontRange} &    0.0 &    2 &   0.0 &     4 & 0   & 3   & ---    & ---  & ---   & --- \\
\texttt{I15South}   &   12.6 &   34 &   6.0 &    19 & 53  & 27  & 1.1\%  & 0.5  & 0.007 & 71 (38) \\
\texttt{I25N}       &    4.7 &   12 &   3.6 &     9 & 30  & 10  & 0.4\%  & 0.2  & 0.004 & --- \\
\texttt{I25S2}      &    3.6 &   17 &   8.7 &    28 & 30  & 43  & 0.8\%  & 0.9  & 0.016 & --- \\
\texttt{I70A}       &   70.6 &  267 &   0.0 &     0 & 80  & 3   & 5.5\%  & 1.4  & 0.017 & 150 (18) \\
\texttt{I70BC}      &   96.5 &  570 &   0.0 &    15 & 73  & 17  & 16.9\% & 6.4  & 0.052 & 160 (15) \\
\texttt{I70D}       &  113.2 &  510 &   0.0 &     0 & 83  & 3   & 8.1\%  & 0.8  & 0.010 & 139 (5) \\
\texttt{I70E}       & 2724.9 & 6153 & 406.1 &  3642 & 100 & 100 & 97.7\% & 12.6 & 0.158 & 94 (26) \\
\texttt{I70F}       &   67.0 &  282 &   0.0 &    14 & 83  & 17  & 7.1\%  & 1.5  & 0.028 & 137 (8) \\
\texttt{I70G}       &  110.6 &  500 &   0.0 &    10 & 97  & 10  & 4.0\%  & 0.3  & 0.007 & 137 (5) \\
\texttt{I70H}       &   94.7 &  357 &   0.0 &     9 & 80  & 7   & 8.4\%  & 2.9  & 0.040 & 165 (26) \\
\texttt{I70I}       &   19.6 &  291 &   0.0 &     9 & 60  & 10  & 3.3\%  & 0.4  & 0.006 & 163 (6) \\
\texttt{I80East}    &    4.1 &   25 &   3.4 &    13 & 30  & 20  & 1.1\%  & 0.4  & 0.006 & 191 (8) \\
\texttt{I80P1}      &    3.4 &   29 &   0.0 &    10 & 20  & 10  & 0.7\%  & 0.3  & 0.005 & 148 (6) \\
\texttt{I80P2}      &   10.8 & 2469 &  11.5 &   748 & 53  & 57  & 16.4\% & 0.6  & 0.005 & 82 (48) \\
\texttt{SLC}        &    0.0 &   12 &   0.0 &     9 & 13  & 10  & 2.3\%  & 3.6  & 0.037 & 83 (43) \\
\bottomrule
\end{tabular}
\end{table}

\texttt{DRCOG}, \texttt{FrontRange} and \texttt{SLC} are essentially clean at these thresholds. \texttt{I15South}, \texttt{I25N} and \texttt{I25S2} carry scattered noise above and below the surface, with any elevated layer weak or absent. Every sortie along the I70 corridor carries a banded layer. In the seven besides \texttt{I70E} the layer sits between \SIrange{137}{165}{\meter} above ground and covers up to a sixth of the occupied cells. \texttt{I80East} and \texttt{I80P1} show the same pattern more weakly.

Two sorties vary within themselves, and a per-sortie median hides it. Both need tile-level screening. In \texttt{I80P2} the noise sits at one end of the collection: the western third is worse than the rest by more than two orders of magnitude. In \texttt{DRCOG} the noise is confined to a small minority of tiles, and we could not establish what distinguishes them (Supplementary Note~2). Quality-control inspection associated that noise with water bodies. The sampling reported here does not confirm the association, so we report it as a visual observation rather than a measured result.

\texttt{I70E} differs in kind from every other sortie. Noise is present in all 30 sampled tiles. The banded layer covers 97.7\% of occupied cells, and below-surface noise appears in every sampled tile. The artifact is not a sparse contaminant of an otherwise clean point cloud. It is a pervasive second surface lying over the terrain. We do not recommend \texttt{I70E} for geometric or semantic analysis, although it retains value as a test case for noise-removal research.

A separate coverage anomaly affects \texttt{DRCOG}. A north--south band centred at \ang{105;0;34.3}~W, of median width \SI{110.7}{\meter}, runs nearly the full length of the sortie. Adjacent collection swaths did not overlap there, and no returns exist. The band accounts for about \SI{3.8}{\square\kilo\meter} of footprint with no data. The released footprints do not reveal it. The two tile columns that bracket the void are adjacent in the tiling grid and their footprint polygons abut, so the geometry implies continuous coverage across empty ground. Occupied extent is recorded instead by each tile's \texttt{proj:bbox}, which is clipped to the returns. The two columns are correspondingly partly filled: the eastern column holds returns over about a third of its footprint area. The supporting checks are reported in Supplementary Note~2.

\subsection*{Validation of STAC records and remote point cloud assets}

Every released STAC Item describes its file correctly, and both access paths resolve to the same files. This check confirms that the catalog describes the distributed data. It does not assess the semantic correctness of point classifications or annotations.

The validator scanned the catalog recursively and identified each STAC Item. It confirmed that each Item carries the required fields, and that its canonical data asset resolves to the expected HTTPS COPC LAZ reference. Asset reachability was checked with an HTTP HEAD request. The file itself was then queried for metadata and compared against the Item properties. The two primary checks compare the Item point count with the count read from the file, and the Item EPSG code with the horizontal CRS read from the file. Because the files declare compound CRS definitions, the extraction selects the projected horizontal component rather than the base geographic or vertical component. Failed rows were retried, to separate transient network failures from persistent inconsistencies. All static STAC Items passed.

The GeoParquet index republishes the same asset and link references, so we verified that it agrees with the catalog it mirrors. Across all 82{,}429 rows, each row's asset references match that row's own COPC LAZ and LAS path columns, and its link references follow the published Item URL scheme. A random sample of rows was compared field by field against the corresponding remote Items and reproduced them exactly. Users may therefore resolve assets through either the static catalog or the index and reach the same files.

\section*{Usage Notes}

\texttt{INSIGHTS-LiDAR} is a research-grade point cloud product, not a survey-grade or operational one. Most operational uses require post-processing, for the registration and noise reasons given in \emph{Technical Validation}. No noise classification is distributed, because \texttt{Classification} is zero for every point. Users who need clean geometry must therefore detect the noise themselves. The effort differs by sortie, so consult Table~\ref{tab:noise-by-sortie} before choosing a study area.

The two families of noise need different treatment. Scattered high and low noise is sparse and free-floating. Conventional statistical-outlier and elevation-based filters catch it. It dominates in \texttt{I15South}, \texttt{I25N}, \texttt{I25S2} and the affected \texttt{SLC} tiles.

The banded artifact layers in the I70 and I80 sorties are different. They are locally dense, so an outlier test passes over them. Use their geometry instead.

Those layers occupy a narrow band \SIrange{137}{191}{\meter} above ground in most affected sorties. Their areal density is roughly an order of magnitude below that of a genuine surface. A height-above-ground filter referenced to a terrain estimate, combined with an areal-density threshold, is therefore more promising. We evaluated no filter and we release no filtered product.

Do not transfer a height threshold between sorties without checking it. Such a threshold is safe in the mountainous corridors, where no real structure reaches those heights. Over the \texttt{DRCOG} or \texttt{SLC} urban cores it would remove buildings, which reach \SI{154}{\meter} above ground.

Three sorties need specific care. Do not use \texttt{I70E} for geometric or semantic analysis, because its artifact layer covers essentially the whole collection; it suits noise-removal research only. Screen \texttt{I80P2} by location rather than as a whole, because its western third is far more affected than the remainder. In \texttt{DRCOG}, mask open water. \texttt{DRCOG} also contains a north--south void of median width \SI{110.7}{\meter} near \ang{105;0;34.3}~W, which runs nearly the length of the sortie. The released footprints do not reveal it, because they abut as though coverage were continuous.

Occupied extent matters for mosaicking, gridding, normalizing by area, and any analysis that reads an empty neighborhood as absence rather than as missing data. For these, prefer \texttt{proj:bbox} to the footprint geometry, because it records the extent the returns actually occupy. Where a tiling grid is rotated relative to the projected axes, \texttt{proj:bbox} circumscribes that extent rather than delimiting it, and is an upper bound. Users who need a strict local density should compute it over an occupied-area estimate. A rasterized valid-return mask, an alpha shape, or a buffered return footprint all serve. Nominal tile area does not, because collection-edge and water-dominated tiles report densities that understate the sampling achieved.

Estimate registration locally, in both the vertical and the horizontal, over the area you actually use. Sorties are not mutually consistent in elevation. Where they overlap they disagree by metres, and no single constant per sortie describes that disagreement. Anyone who mosaics sorties, differences them for change detection, or derives elevation models across a sortie boundary should estimate and remove the local displacement first.

Where a local estimate is impractical, use a per-sortie constant \emph{plus} an along-track drift instead. \emph{Technical Validation} reports the performance of that model, and the released validation code produces its coefficients. The correction is one-dimensional, and is fitted along each corridor only. Do not assume the vertical residual from the control points transfers to your area. A vertical accuracy figure must come from local control or from an independent elevation product.

The same holds in the horizontal. A displacement of order a metre can exceed the width of a curb or a lane edge. Feature-scale work against agency GIS, imagery, or survey products therefore needs a locally estimated translation, not trust in the absolute georeferencing. The displacement is systematic rather than random, so one local translation removes most of it. An unadjusted overlay, by contrast, displaces features consistently rather than symmetrically, so the error does not average out across a study area. The displacement also varies within and between sorties, so no single per-sortie correction is supported.

Three sorties carry no horizontal measurement. \texttt{DRCOG} and \texttt{I25N} are too flat for the elevation-gradient method, and \texttt{I80East} varies too much along its length. That absence is not evidence of a small error. Treat the displacements measured elsewhere in the release, which are east-southeast in every case, as the best available prior.

Users who need strict horizontal accuracy should co-register against an independent source of known coordinates. Surveyed control, agency planimetric or cadastral layers, and orthoimagery of documented accuracy all serve. Match features such as building corners, curb returns, or pavement markings. Where the chosen reference carries terrain relief, the elevation-gradient method of \emph{Technical Validation} applies directly, and the released code implements it.

\texttt{INSIGHTS-GIS-Surface-Labels} is a GIS-conflated surface-label layer, not point-level ground truth. It is fit for weak supervision over wide, well-mapped surfaces such as roads. For narrow surfaces such as sidewalks, treat it as an approximate spatial prior only. Its source polygons predate the June 2025 collection, so construction, demolition, or resurfacing can produce local disagreement.

The driveway class needs particular care, because procurement rather than ground condition determines its coverage. An unlabeled ground point therefore carries no evidence that a driveway is absent. Check the DRCOG driveway layer over your area first. Where no polygons exist, treat those tiles as unlabeled for driveways rather than as negative examples. Users who combine this product with the manual labels should also compare the two \texttt{class-map.metadata.json} definitions. Do not assume that identically named classes are equivalent, because the driveway and sidewalk classes differ in scope between the two products.

\texttt{INSIGHTS-Manual-Semantic-Labels} is a QC-stratified annotation resource, not a train, validation, and test benchmark. Report primary semantic segmentation metrics on Tier~1. Tier~2 labels remain useful for training, semi-supervised learning, and noisy-label work, but stratify results by tier rather than pooling them with Tier~1. Tier~0 tiles serve as negative controls.

The QC fields aid filtering; they are not per-class audits. A blank issue field means the issue was not noted, not that it is absent. Even at Tier~1, do not treat the annotations as exhaustive ground truth. Residual error concentrates at feature boundaries, and on small, low-relief, occluded, or curvilinear features.

Whole-sortie and tile-level access suit different tasks. COPC supports HTTP range requests, so a whole-sortie file can be opened from object storage in a browser-based viewer without transferring it in full. That path suits interactive inspection. The tile-level COPCs are individually addressable and indexed, and are the unit for scripted analysis.

Begin retrieval from the GeoParquet index rather than from the bulk archive. The index carries each tile's footprint, QC tier, per-class point counts, and asset URLs. Tiles can therefore be selected by area, label quality, or class content, then fetched individually. The archive at \pathurl{data/qc-splits-final.zip} is for whole-product transfer, not for subsetting.

\section*{Data Availability}

The data is openly accessible under a CC-BY-4.0 license and hosted on AWS S3 at \pathurl{s3://arpa-i-insights}. Its DOI is \pathurl{10.5281/zenodo.25019558}. Key links are provided below.
\begin{itemize}
    \item INSIGHTS-LiDAR index \url{https://arpa-i-insights.s3.us-west-2.amazonaws.com/lidar/v1/stac/index/items.parquet}
    \item INSIGHTS-LiDAR STAC collection \url{https://arpa-i-insights.s3.us-west-2.amazonaws.com/lidar/v1/stac/collection.json}
    \item Class-map JSON Schema, shared by both label products, current format \url{https://arpa-i-insights.s3.us-west-2.amazonaws.com/labels/schemas/class-map.schema.json}
    \item Class-map JSON Schema, immutable by format version, at \pathurl{labels/schemas/class-map/{schema_version}/class-map.schema.json}; every published format version is retained so that archived class maps remain validatable
    \item Class maps, immutable by content revision, at \pathurl{labels/{product}/v1/metadata/class-map/{content_version}/class-map.metadata.json}, with a \texttt{CHANGELOG.md} beside each class map recording what changed at each revision
    \item INSIGHTS-GIS-Surface-Labels index \url{https://arpa-i-insights.s3.us-west-2.amazonaws.com/labels/gis-surface/v1/index/gis-surface-labels-index.geoparquet}
    \item INSIGHTS-GIS-Surface-Labels class map \url{https://arpa-i-insights.s3.us-west-2.amazonaws.com/labels/gis-surface/v1/metadata/class-map.metadata.json}
    \item INSIGHTS-Manual-Semantic-Labels index \url{https://arpa-i-insights.s3.us-west-2.amazonaws.com/labels/manual-semantic/v1/index/manual-semantic-labels-index.geoparquet}
    \item INSIGHTS-Manual-Semantic-Labels class map \url{https://arpa-i-insights.s3.us-west-2.amazonaws.com/labels/manual-semantic/v1/metadata/class-map.metadata.json}
    \item INSIGHTS-Manual-Semantic-Labels tiles bulk download \url{https://arpa-i-insights.s3.us-west-2.amazonaws.com/labels/manual-semantic/v1/data/qc-splits-final.zip}
    \item INSIGHTS-Manual-Semantic-Labels QC record \url{https://arpa-i-insights.s3.us-west-2.amazonaws.com/labels/manual-semantic/v1/metadata/manual_semantic_labels_qc.jsonl}
\end{itemize}

The release also depends on several secondary datasets, all of which are separately published and independently citable. The DRCOG planimetric layers are the source geometry for \texttt{INSIGHTS-GIS-Surface-Labels}:
\begin{itemize}
    \item Edge of Pavement Polygons 2024 \url{https://data.drcog.org/dataset/edge-of-pavement-polygons-2024}
    \item Driveways 2024 \url{https://data.drcog.org/dataset/driveways-2024}
    \item Sidewalk Polygons 2024 \url{https://data.drcog.org/dataset/sidewalk-polygons-2024}
\end{itemize}

The remaining secondary datasets were used to characterize the release or to select and support the annotation subset, and are not redistributed here:
\begin{itemize}
    \item Annual NLCD Collection 1 Science Products~\cite{USGS_Annual_NLCD_2024}, used for the land-cover characterization of the dataset footprint \url{https://doi.org/10.5066/P94UXNTS}
    \item National Land Cover Database (NLCD) 2021 Products~\cite{USGS_NLCD_2021}, used for the open-water analysis of the low-density tile tail \url{https://doi.org/10.5066/P9JZ7AO3}
    \item USGS 3DEP \SI{1}{\meter} digital elevation model~\cite{USGS_3DEP_1m}, used as the external reference for the independent georegistration assessment \pathurl{s3://prd-tnm/StagedProducts/Elevation/1m/}
    \item Major TOM Sentinel-2 embeddings~\cite{EmbeddedMajorTOM}, used as the satellite-derived scene representation in the stratified sampling of annotation tiles \url{https://arxiv.org/abs/2412.05600}
    \item OpenStreetMap~\cite{OSM}, used for the infrastructure metrics in the annotation sampling and for contextual imagery during annotation \url{https://www.openstreetmap.org}
\end{itemize}

The ground control point survey used for the georegistration adjustment described in Methods is not released with the dataset and is not available for redistribution. The georegistration residuals computed from it are reported in Technical Validation, together with the limits this places on their interpretation and the independent checks that do not depend on it.

Contextual satellite imagery from Global Enhanced GEOINT Delivery~\cite{maxar_gegd} was displayed to annotators as an interpretation aid only. It was not used as a model input, is not part of the released data, and is not openly redistributable; readers without access to it can reproduce the annotation workflow using the openly available contextual sources listed above.

\section*{Code Availability}

Example code for access and use of the dataset is available under the MIT License at \url{https://github.com/VolpeUSDOT/ARPA-I_INSIGHTS_Documentation}.

\printbibliography[heading=bibintoc,title={References}]

\section*{Author Contributions}

J.L. led manuscript preparation, annotation campaign, use case and reference code development, and dataset organization and publication; J.K. led LiDAR dataset processing and annotation quality control; R.G. contributed to flight campaign coordination and stakeholder engagement; E.M. contributed to figure creation, stakeholder engagement, use case development, and reference software and documentation; and J.A. led stakeholder engagement and program development. All contributed to manuscript review.

\section*{Competing Interests}

The authors declare no competing interests.

\section*{Acknowledgements}

We gratefully acknowledge US Department of Transportation ARPA-I for funding the research. We thank the UDOT, CDOT, SLC, and DRCOG  stakeholders for providing their time and insights to help inform the construction of the dataset. We would also like to recognize the members of the USDOT Volpe Center, DRCOG, and CDOT who served as annotators for the semantic segmentation dataset. We also thank the AWS Open Data program for hosting the dataset.

\section*{Funding}

This material was funded by the Department of Transportation under Air Force Contract No. FA8702-15-D-0001 or FA8702-25-D-B002.

\end{document}